%% file: main.tex
\documentclass[11pt,a4paper]{amsart}

\usepackage{geometry}
\usepackage{amsmath, amssymb, amsthm, mathtools}
\usepackage{graphicx}
\usepackage{booktabs}
\usepackage{xcolor}
\usepackage[authoryear,round]{natbib}
\usepackage[hidelinks]{hyperref}

\graphicspath{{figures/}}

\newcommand{\novel}[1]{#1}
\newcommand{\rev}[1]{#1}
\hypersetup{
  pdftitle={High-Dimensional Wide-Layer Asymptotics and Error-Driven Spectral Evolution of Hidden-Layer Eigen-Representations in Neural Networks},
  pdfauthor={Yugo Nakayama},
  pdfkeywords={Neural networks, High-dimensional wide-layer asymptotics, SSEM, Hidden-layer Gram matrix, NTK, muP, Imbalanced classification bias, Neural collapse}
}

\numberwithin{equation}{section}

\theoremstyle{plain}
\newtheorem{theorem}{Theorem}[section]
\newtheorem{lemma}[theorem]{Lemma}
\newtheorem{proposition}[theorem]{Proposition}
\newtheorem{corollary}[theorem]{Corollary}

\theoremstyle{definition}

\newtheorem{assumption}[theorem]{Assumption}

\theoremstyle{remark}
\newtheorem{remark}[theorem]{Remark}

\DeclareMathOperator{\tr}{tr}

\DeclareMathOperator{\diag}{diag}
\DeclareMathOperator{\rank}{rank}
\DeclareMathOperator{\erank}{erank}
\DeclareMathOperator{\PR}{PR}
\DeclareMathOperator{\Cov}{Cov}
\DeclareMathOperator{\Var}{Var}

\newcommand{\R}{\mathbb{R}}

\newcommand{\cL}{\mathcal{L}}

\newcommand{\opnorm}[1]{\|#1\|_2}
\newcommand{\fnorm}[1]{\|#1\|_F}
\newcommand{\ip}[2]{\langle #1, #2 \rangle}

\makeatletter
\def\@setaddresses{}
\renewcommand{\@setauthors}{%
  \begingroup
  \def\thanks{\protect\thanks@warning}%
  \trivlist
  \centering\footnotesize \@topsep30\p@\relax
  \advance\@topsep by -\baselineskip
  \item\relax
  \author@andify\authors
  \def\\{\protect\linebreak}%
  {\large\MakeUppercase{\authors}}%
  \ifx\@empty\addresses
  \else
    \par\vspace{4pt}
    {\normalfont\normalsize\itshape Independent researcher}%
  \fi
  \endtrivlist
  \endgroup
}
\makeatother

\title[High-Dimensional Wide-Layer Asymptotics of Hidden-Layer Eigen-Representations]{High-Dimensional Wide-Layer Asymptotics and Error-Driven Spectral Evolution of Hidden-Layer Eigen-Representations in Neural Networks}

\author{Yugo Nakayama}
\address{Independent researcher}
\date{20 December 2026}

\begin{document}

\begin{abstract}
We investigate how the hidden-layer eigen-representations of a neural network evolve as prediction error decreases, placing the high-dimensional wide-layer asymptotic regime ($m_\ell \to \infty$ with fixed $n$) at the center of our analysis. Working with the sample-normalized Gram matrix $G^{(\ell)} = n^{-1}(H^{(\ell)})^\top H^{(\ell)}$ and its width-normalized counterpart $\overline{G}^{(\ell)} = m_\ell^{-1}(H^{(\ell)})^\top H^{(\ell)}$, we establish a unified spectral theory. First, for finite-width networks, we derive an exact residual-driven differential equation for $\dot{G}^{(\ell)}$, closed-form error-to-eigenvalue sensitivities ($\lambda_j^{(1)} = y_j - |e_j|$ for $L=2$ and $\lambda_j^{(\ell)} = s_j^{2\ell/L}$ for balanced depth-$L$ linear networks), and distribution-free Weyl and Davis--Kahan perturbation bounds governed by $\sqrt{\cL(t_1) - \cL(t_2)}$. Second, in the high-dimensional wide-layer limit $m_\ell \to \infty$ ($n$ fixed), we prove: (i)~a deterministic geometric representation $\overline{G}^{(1)}(0) \xrightarrow{p} K^{(1)}$ at rate $\mathcal{O}_p(m^{-1/2})$ with pairwise distance concentration; (ii)~an asymptotic phase transition in which neural tangent kernel (NTK) scaling freezes the hidden layer in the non-strongly spiked (NSSE) geometric limit ($\opnorm{\overline{G}^{(1)}(T) - K^{(1)}} = \mathcal{O}_p(m^{-1/2})$), whereas maximal-update ($\mu$P) feature learning injects $\Theta_p(m)$ task-aligned spikes into the feature covariance, inducing a strongly spiked eigenvalue model (SSEM) transition; and (iii)~an explicit imbalanced-class bias $\kappa = \bar{\tau}_1/n_1 - \bar{\tau}_2/n_2$ in the final linear readout layer (shared asymptotically by minimum-norm MSE and implicit maximum-margin training) that causes strong inconsistency under frozen representations whenever $\bar{\Delta} < \kappa$ and is eliminated either by a bias-corrected (BC) intercept or by $\mu$P-driven within-class collapse (NC1). Third, in the terminal error regime, we prove that neural collapse drives the participation ratio and effective rank to $C-1$ via a dynamic NSSEM-to-SSEM transition. Numerical experiments on wide-layer networks, nonlinear MLPs, and three UCI benchmarks confirm the theory.
\end{abstract}

\keywords{Neural networks, High-dimensional wide-layer asymptotics, Strongly spiked eigenvalue model (SSEM), Hidden-layer Gram matrix, Neural tangent kernel, Maximal update parameterization, Imbalanced classification bias, Neural collapse}

\maketitle

\input{sections/01_intro}
\input{sections/02_preliminaries}
\input{sections/03_dynamics}
\input{sections/05_perturbation_bounds}
\input{sections/06_hdlss_asymptotics}
\input{sections/06_terminal_collapse}
\input{sections/07_experiments}
\input{sections/08_conclusion}

\section*{Acknowledgments}
Parts of the drafting and technical editing of this manuscript were assisted by large language models, including Google's Gemini (Neon). The author takes full responsibility for the correctness of all mathematical statements, proofs, and numerical results.

\bibliographystyle{plainnat}
\bibliography{references}

\end{document}

%% file: sections/01_intro.tex
\section{Introduction}
\label{sec:intro}

In overparameterized neural networks, intermediate layers are routinely far wider than the sample size ($m_\ell \gg n$). Viewed from high-dimensional multivariate statistics, the hidden activation matrix $H^{(\ell)} \in \R^{m_\ell \times n}$ is therefore a genuinely high-dimensional feature representation in which the hidden width $m_\ell$ plays the role of the ambient dimension as $m_\ell \to \infty$ \citep{hall2005geometric, aoshima2018review}. A central theoretical question is how the eigen-representation of layer $\ell$---captured by the Gram matrix $G^{(\ell)} = n^{-1}(H^{(\ell)})^\top H^{(\ell)}$ and its width-normalized counterpart $\overline{G}^{(\ell)} = m_\ell^{-1}(H^{(\ell)})^\top H^{(\ell)}$---evolves as training error decreases, and how this spectral evolution governs generalization at the final linear readout layer.

Existing analyses address pieces of this question across three distinct literatures. Infinite-width scaling theories contrast neural tangent kernel (NTK) lazy training \citep{jacot2018neural, lee2019wide, chizat2019lazy}, where hidden activations freeze near initialization, against maximal-update ($\mu$P) feature learning \citep{yang2021feature, yang2022tensor}, where activations undergo $\Theta(1)$ reorganization. Exact dynamical solutions for balanced deep linear networks \citep{saxe2014exact, arora2018optimization, arora2019implicit} characterize spectral bias \citep{rahaman2019spectral} but rely on linear activations and exact whitening. High-dimensional multivariate statistics establishes deterministic geometric representations \citep{hall2005geometric, marron2007distance, ahn2007right}, the dichotomy between non-strongly spiked eigenvalue (NSSE) and strongly spiked eigenvalue (SSEM) models \citep{johnstone2001distribution, baik2006eigenvalues, paul2007asymptotics, jung2009pca, yata2012effective, yata2013pca, ishii2014first, aoshima2018review, aoshima2018two}, and imbalanced-class bias and bias-corrected (BC) remedies for high-dimensional margin classifiers \citep{cortes1995support, nakayama2017support, nakayama2020bias, nakayama2021robust, nakayama2021clustering, nakayama2022optimal, nakayama2024test, nakayama2026spiked, nakayama2026outliers}. Finally, terminal-phase classification studies document neural collapse onto a simplex equiangular tight frame (ETF) \citep{papyan2020prevalence, mixon2022neural, han2022neural, fang2021exploring} and implicit convergence of gradient descent to maximum-margin directions \citep{soudry2018implicit}.

\subsection{Contributions and Organization}
\novel{This paper unifies these perspectives around a single thesis: wide hidden layers ($m_\ell \to \infty$, fixed $n$) obey a high-dimensional asymptotic theory in which error-driven training governs the transition from a deterministic NSSE geometric representation to a task-aligned SSEM regime, directly determining imbalanced-class readout consistency.} Specifically:
\begin{enumerate}
  \item \emph{Exact error-driven dynamics and sensitivities (Section~\ref{sec:gram_dynamics}).} \novel{We derive an exact differential equation for $\dot{G}^{(\ell)}$ in terms of the residual $E = f(X) - Y$ (Theorem~\ref{thm:gram_flow}), obtain the eigenmode error-alignment law (Corollary~\ref{cor:error_alignment}), and establish closed-form sensitivities $\frac{d\lambda_j^{(\ell)}}{d|e_j|}$, $\frac{d\lambda_j^{(\ell)}}{d\cL_j}$, and the $L=2$ linear law $\lambda_j^{(1)} = y_j - |e_j|$ (Theorem~\ref{thm:balanced_ode}).}
  \item \emph{Distribution-free loss-drop perturbation bounds (Section~\ref{sec:perturbation_bounds}).} \novel{For arbitrary depth-$L$ Lipschitz networks, we prove a universal weight- and activation-drift bound in terms of $\sqrt{\cL(t_1) - \cL(t_2)}$ (Theorem~\ref{thm:weight_drift}) and propagate it via Weyl's inequality \citep{weyl1912asymptotische, horn2012matrix} and the Davis--Kahan $\sin\Theta$ theorem \citep{davis1970rotation, yu2015useful} (Theorems~\ref{thm:weyl_nn}--\ref{thm:dk_nn}), recovering the finite-width NTK vs.\ $\mu$P dichotomy (Corollary~\ref{cor:lazy_vs_feature}).}
  \item \emph{High-dimensional wide-layer asymptotics as $m_\ell \to \infty$ (Section~\ref{sec:hdlss_asymptotics}, centerpiece).} \novel{Using $\overline{G}^{(\ell)} = m_\ell^{-1}(H^{(\ell)})^\top H^{(\ell)}$, we prove: (a)~$\mathcal{O}_p(m^{-1/2})$ convergence to the deterministic NNGP geometric representation $K^{(1)}$ (Theorem~\ref{thm:hdlss_geom}); (b)~an asymptotic phase transition separating NTK freezing in the NSSE limit from $\mu$P-induced $\Theta_p(m)$ SSEM spikes (Theorem~\ref{thm:hdlss_dichotomy}); and (c)~an explicit imbalanced-class readout bias $\kappa = \bar{\tau}_1/n_1 - \bar{\tau}_2/n_2$ shared asymptotically by minimum-norm MSE and implicit maximum-margin readouts, which causes strong inconsistency whenever $\bar{\Delta} < \kappa$ and is eliminated by BC intercept adjustment or $\mu$P within-class collapse (Theorem~\ref{thm:readout_bias}).}
  \item \emph{Terminal spectral collapse and empirical verification (Sections~\ref{sec:terminal_collapse}--\ref{sec:experiments}).} \novel{We prove convergence of the participation ratio and effective rank \citep{roy2007effective} to $C-1$ (Theorem~\ref{thm:terminal_rank}), a finite-error lower bound (Proposition~\ref{prop:res_gap}), and a dynamic NSSEM-to-SSEM criterion (Proposition~\ref{prop:nssem_ssem}), validated across wide-layer asymptotics ($m \in [64, 4096]$), nonlinear MLP bounds, and three UCI benchmarks.}
\end{enumerate}

%% file: sections/02_preliminaries.tex
\section{Problem Setup and Notation}
\label{sec:preliminaries}

For a matrix $A \in \R^{p \times q}$, let $\opnorm{A}$ and $\fnorm{A} = \sqrt{\tr(A^\top A)}$ denote its spectral and Frobenius norms, and $A \odot B$ the Hadamard product. Eigenvalues of a real symmetric matrix $S \in \R^{n \times n}$ are ordered as $\lambda_1(S) \ge \dots \ge \lambda_n(S)$.

Given data matrices $X = [x_1, \dots, x_n] \in \R^{d \times n}$ and $Y = [y_1, \dots, y_n] \in \R^{c \times n}$, consider a depth-$L$ feedforward network ($L \ge 2$) with widths $m_0 = d, m_1, \dots, m_{L-1}, m_L = c$, weights $W = (W^{(1)}, \dots, W^{(L)})$ ($W^{(\ell)} \in \R^{m_\ell \times m_{\ell-1}}$), and elementwise activation $\phi : \R \to \R$. Setting $H^{(0)} = X$, forward propagation is
\begin{equation}
  Z^{(\ell)} = W^{(\ell)} H^{(\ell-1)}, \quad
  H^{(\ell)} = \phi\bigl(Z^{(\ell)}\bigr) \;\; (\ell = 1, \dots, L-1), \quad
  f(X) = W^{(L)} H^{(L-1)},
  \label{eq:fwd_hidden}
\end{equation}
with $D^{(\ell)} = \phi'(Z^{(\ell)})$ (biases absorbed into $W^{(\ell)}$). We write the residual matrix as $E = f(X) - Y \in \R^{c \times n}$ and consider the empirical squared error loss
\begin{equation}
  \cL(W) = \frac{1}{2n}\fnorm{E}^2 = \frac{1}{2n}\tr(E^\top E).
  \label{eq:mse_loss}
\end{equation}
(For any smooth loss $\cL(f(X), Y)$, the backpropagation formulas below hold upon replacing $E$ by $n\nabla_{f(X)}\cL$.)

To study layer geometry invariantly under orthogonal rotations of hidden units, we define for each $\ell \in \{0, \dots, L\}$ the sample-normalized Gram matrix, its width-normalized high-dimensional counterpart, and the feature covariance matrix:
\begin{equation}
  G^{(\ell)} = \frac{1}{n}\bigl(H^{(\ell)}\bigr)^\top H^{(\ell)} \in \R^{n \times n}, \quad
  \overline{G}^{(\ell)} = \frac{1}{m_\ell}\bigl(H^{(\ell)}\bigr)^\top H^{(\ell)} = \frac{n}{m_\ell} G^{(\ell)}, \quad
  \Sigma^{(\ell)} = \frac{1}{n} H^{(\ell)}\bigl(H^{(\ell)}\bigr)^\top \in \R^{m_\ell \times m_\ell}.
\end{equation}
Since $G^{(\ell)}$ and $\Sigma^{(\ell)}$ share the same positive eigenvalues $\lambda_1^{(\ell)} \ge \dots \ge \lambda_{r_\ell}^{(\ell)} > 0$ ($r_\ell = \rank(H^{(\ell)})$), we refer to the eigendecomposition $\{(\lambda_j^{(\ell)}, u_j^{(\ell)})\}_{j=1}^n$ of $G^{(\ell)}$ as the \emph{eigen-representation} of layer $\ell$. Spectral concentration is measured via normalized weights $p_j^{(\ell)} = \lambda_j^{(\ell)} / \tr(G^{(\ell)})$ through the participation ratio and entropy-based effective rank \citep{roy2007effective}:
\begin{equation}
  \PR\bigl(G^{(\ell)}\bigr) = \frac{\bigl(\tr(G^{(\ell)})\bigr)^2}{\tr\bigl((G^{(\ell)})^2\bigr)}, \qquad
  \erank\bigl(G^{(\ell)}\bigr) = \exp\!\left(-\sum_{j=1}^n p_j^{(\ell)} \log p_j^{(\ell)}\right).
  \label{eq:pr_def}
\end{equation}

%% file: sections/03_dynamics.tex
\section{Error-Driven Gram and Spectral Dynamics}
\label{sec:gram_dynamics}
\label{sec:spectral_dynamics}

Under continuous-time gradient flow with learning rate $\eta > 0$ (assuming $\phi \in C^1(\R)$ and a $C^1$ trajectory $W(t)$ on $[0, T]$, standard in continuous-time analyses \citealt{saxe2014exact, arora2018optimization, chizat2019lazy}; piecewise-linear activations such as $\mathrm{ReLU}$ are handled directly in Section~\ref{sec:perturbation_bounds}), the backpropagated errors $B^{(L)} = E$, $B^{(\ell)} = D^{(\ell)} \odot ((W^{(\ell+1)})^\top B^{(\ell+1)})$ ($\ell = L-1, \dots, 1$) yield the weight gradients
\begin{equation}
  \dot{W}^{(k)}(t) = -\eta \, \nabla_{W^{(k)}} \cL(W(t)) = -\frac{\eta}{n} B^{(k)}(t) \bigl(H^{(k-1)}(t)\bigr)^\top
  \qquad (k = 1, \dots, L),
  \label{eq:grad_flow}
\end{equation}
and the exact energy-dissipation identity
\begin{equation}
  \frac{d}{dt}\cL(W(t)) = -\eta \sum_{k=1}^L \fnorm{\nabla_{W^{(k)}}\cL}^2 = -\frac{1}{\eta} \sum_{k=1}^L \fnorm{\dot{W}^{(k)}}^2 \le 0.
  \label{eq:loss_dissipation}
\end{equation}
For reference in subsequent proofs, we denote the standard backpropagation identity \eqref{eq:grad_flow} as Lemma~\ref{lem:backprop}.
\begin{lemma}[Backpropagated Weight Gradients]
\label{lem:backprop}
For $\cL(W) = \frac{1}{2n}\fnorm{E}^2$, $\nabla_{W^{(\ell)}}\cL(W) = \frac{1}{n} B^{(\ell)} (H^{(\ell-1)})^\top$ with $B^{(L)} = E$ and $B^{(\ell)} = D^{(\ell)} \odot ((W^{(\ell+1)})^\top B^{(\ell+1)})$.
\end{lemma}

For a deep linear network ($\phi(z) = z$), let $P_{b,a} = W^{(b)} \cdots W^{(a+1)}$ ($b > a$) and $P_{a,a} = I_{m_a}$.

\begin{theorem}[\novel{Exact Evolution of the Hidden-Layer Gram Matrix}]
\label{thm:gram_flow}
Along the gradient flow \eqref{eq:grad_flow}, for every $\ell \in \{1, \dots, L-1\}$:
\begin{enumerate}
  \item \emph{(General nonlinear network.)} $\dot{H}^{(\ell)} = D^{(\ell)} \odot \bigl(-\eta B^{(\ell)} G^{(\ell-1)} + W^{(\ell)} \dot{H}^{(\ell-1)}\bigr)$ ($\dot{H}^{(0)} = 0$), and
  \begin{equation}
    \dot{G}^{(\ell)} = \frac{1}{n}\Bigl(\bigl(H^{(\ell)}\bigr)^\top \dot{H}^{(\ell)} + \bigl(\dot{H}^{(\ell)}\bigr)^\top H^{(\ell)}\Bigr).
    \label{eq:g_flow_nl}
  \end{equation}
  \item \emph{(Deep linear network.)} Setting $C_k^{(\ell)} = \frac{1}{n} P_{L,k} P_{\ell,k}^\top H^{(\ell)} \in \R^{c \times n}$,
  \begin{equation}
    \dot{G}^{(\ell)} = -\eta \sum_{k=1}^{\ell} \Bigl(\bigl(C_k^{(\ell)}\bigr)^\top E \, G^{(k-1)} + G^{(k-1)} E^\top C_k^{(\ell)}\Bigr).
    \label{eq:g_flow_lin}
  \end{equation}
  In particular, for $L=2$, $\dot{G}^{(1)} = -\frac{\eta}{n}\bigl(f(X)^\top E G^{(0)} + G^{(0)} E^\top f(X)\bigr)$.
\end{enumerate}
\end{theorem}

\begin{proof}
Differentiating $H^{(\ell)} = \phi(W^{(\ell)} H^{(\ell-1)})$ gives $\dot{H}^{(\ell)} = D^{(\ell)} \odot (\dot{W}^{(\ell)} H^{(\ell-1)} + W^{(\ell)}\dot{H}^{(\ell-1)})$. Substituting \eqref{eq:grad_flow} yields $\dot{W}^{(\ell)} H^{(\ell-1)} = -\frac{\eta}{n} B^{(\ell)} (H^{(\ell-1)})^\top H^{(\ell-1)} = -\eta B^{(\ell)} G^{(\ell-1)}$, proving part~(1). For $\phi(z) = z$, $B^{(k)} = P_{L,k}^\top E$, so unrolling the linear recursion yields $\dot{H}^{(\ell)} = -\eta \sum_{k=1}^\ell P_{\ell,k} P_{L,k}^\top E G^{(k-1)}$; substituting into \eqref{eq:g_flow_nl} gives \eqref{eq:g_flow_lin}.
\end{proof}

By Hadamard's first-order variational formulas for a smoothly varying symmetric matrix $G(t)$ with simple eigenvalue $\lambda_j(t)$ and orthonormal eigenvectors $\{u_s(t)\}$ \citep{horn2012matrix}, $\dot{\lambda}_j = u_j^\top \dot{G} u_j$ and $\dot{u}_j = \sum_{s \neq j} \frac{u_s^\top \dot{G} u_j}{\lambda_j - \lambda_s} u_s$. Combining this with \eqref{eq:g_flow_lin} yields the following error-alignment law.

\begin{corollary}[\novel{Error-Alignment Law for Hidden Eigenmodes}]
\label{cor:error_alignment}
At any simple eigenvalue $\lambda_j^{(\ell)}(t)$ of $G^{(\ell)}(t)$ in a deep linear network,
\begin{equation}
  \dot{\lambda}_j^{(\ell)} = -2\eta \sum_{k=1}^{\ell} \bigl(u_j^{(\ell)}\bigr)^\top G^{(k-1)} E^\top C_k^{(\ell)} u_j^{(\ell)}, \qquad
  \frac{d}{dt}\tr\bigl(G^{(\ell)}\bigr) = -2\eta \sum_{k=1}^{\ell} \tr\Bigl(G^{(k-1)} E^\top C_k^{(\ell)}\Bigr).
  \label{eq:eigval_lin}
\end{equation}
\end{corollary}

In the classical balanced, whitened linear regime \citep{saxe2014exact, arora2018optimization}, where $\frac{1}{n} X X^\top = I_d$, $(W^{(\ell+1)}(0))^\top W^{(\ell+1)}(0) = W^{(\ell)}(0)(W^{(\ell)}(0))^\top$ (conserved for all $t \ge 0$ under \eqref{eq:grad_flow}), and $W_{\mathrm{tot}}(0) = U_Y \diag(s_1(0),\dots,s_r(0)) V_X^\top$ is aligned with the SVD $\frac{1}{n} Y X^\top = U_Y \diag(y_1,\dots,y_r) V_X^\top$ ($0 < s_j(0) < y_j$), the modes decouple completely and yield exact closed-form error-to-eigenvalue sensitivities.

\begin{theorem}[\novel{Exact Power-Law and Error--Eigenvalue Sensitivity}]
\label{thm:balanced_ode}
Under the balanced, whitened, aligned initialization above, let $e_j(t) = y_j - s_j(t)$ and $\cL_j = \frac{1}{2} e_j^2$ ($j = 1, \dots, r$). Then for all $t \ge 0$ and $\ell \in \{1, \dots, L-1\}$:
\begin{equation}
  \lambda_j^{(\ell)}(t) = s_j(t)^{2\ell/L} = \bigl(y_j - |e_j(t)|\bigr)^{2\ell/L}, \qquad
  \dot{s}_j(t) = \eta L \, s_j(t)^{2-2/L} e_j(t).
  \label{eq:power_law}
\end{equation}
In particular, for $L = 2$, $\lambda_j^{(1)}(t) = y_j - |e_j(t)|$, and for general $L \ge 2$,
\begin{equation}
  \frac{d\lambda_j^{(\ell)}}{d|e_j|} = -\frac{2\ell}{L}\bigl(y_j - |e_j|\bigr)^{\frac{2\ell}{L} - 1}, \qquad
  \frac{d\lambda_j^{(\ell)}}{d\cL_j} = -\frac{2\ell}{L} \frac{\bigl(y_j - \sqrt{2\cL_j}\bigr)^{\frac{2\ell}{L} - 1}}{\sqrt{2\cL_j}}.
  \label{eq:sensitivity}
\end{equation}
\end{theorem}

\begin{proof}
Balancedness $(W^{(\ell+1)})^\top W^{(\ell+1)} = W^{(\ell)}(W^{(\ell)})^\top$ implies that all layers share identical singular values $S^{1/L}$ and aligned singular spaces \citep{arora2018optimization}, so $H^{(\ell)} = Q_\ell S^{\ell/L} V_X^\top X$ and $\Sigma^{(\ell)} = \frac{1}{n} H^{(\ell)}(H^{(\ell)})^\top = Q_\ell S^{2\ell/L} Q_\ell^\top$ via $\frac{1}{n} XX^\top = I_d$. Hence $\lambda_j^{(\ell)} = s_j^{2\ell/L}$. Differentiating $W_{\mathrm{tot}}$ along \eqref{eq:grad_flow} yields $\dot{s}_j = \eta \sum_{k=1}^L s_j^{2(L-k)/L}(y_j - s_j) s_j^{2(k-1)/L} = \eta L s_j^{2-2/L} e_j$, preserving $0 < s_j(t) < y_j$. Substituting $s_j = y_j - |e_j|$ and $|e_j| = \sqrt{2\cL_j}$ and applying the chain rule gives \eqref{eq:sensitivity}.
\end{proof}

%% file: sections/05_perturbation_bounds.tex
\section{Non-Asymptotic Perturbation Bounds for Nonlinear Networks}
\label{sec:perturbation_bounds}

In general nonlinear networks, the eigenmodes of $G^{(\ell)}(t)$ no longer decouple exactly. Nevertheless, we can bound the total change in the Gram matrix, its eigenvalues, and its eigenspaces solely in terms of the decrease in empirical loss $\cL(t_1) - \cL(t_2)$ over any training interval $[t_1, t_2]$.

\begin{assumption}[Lipschitz Activation and Bounded Trajectory]
\label{ass:lipschitz}
\begin{enumerate}
  \item The elementwise activation function $\phi : \R \to \R$ is $L_\phi$-Lipschitz continuous: $|\phi(a) - \phi(b)| \le L_\phi |a - b|$ for all $a, b \in \R$.
  \item On the finite training interval $[t_1, t_2]$, the weight and activation norms remain finite: $M_k = \sup_{t \in [t_1, t_2]} \opnorm{W^{(k)}(t)} < \infty$ and $B_{k-1} = \sup_{t \in [t_1, t_2]} \fnorm{H^{(k-1)}(t)} < \infty$ for $k = 1, \dots, L$.
\end{enumerate}
\end{assumption}

\begin{remark}[Minimal Assumptions in Section~\ref{sec:perturbation_bounds}]
Unlike Section~\ref{sec:spectral_dynamics}, the bounds in this section require \emph{no} distributional, whitening, balancedness, or alignment assumptions. Part~(1) holds for all standard activations ($\mathrm{ReLU}$ and $\tanh$ have $L_\phi = 1$; sigmoid has $L_\phi = 1/4$). Part~(2) holds automatically whenever $W(t)$ is continuous on the compact interval $[t_1, t_2]$, and is quantitatively guaranteed by the energy bound \eqref{eq:weight_drift_bound} below. \rev{For nonsmooth piecewise-linear activations such as $\mathrm{ReLU}$, the energy-dissipation identity \eqref{eq:loss_dissipation} and Theorem~\ref{thm:weight_drift} extend directly to any absolutely continuous trajectory $W(t)$ of the Clarke subdifferential inclusion $\dot{W}(t) \in -\eta\,\partial^C \cL(W(t))$ satisfying the chain rule almost everywhere (guaranteed for definable/semialgebraic ReLU losses).} For eigenspace rotation (Theorem~\ref{thm:dk_nn}), the only additional requirement is a positive eigengap $\delta_S^{(\ell)}(t_1) > 0$, which is the standard separation condition of the Davis--Kahan theorem \citep{davis1970rotation, yu2015useful}.
\end{remark}

Notice that Assumption~\ref{ass:lipschitz} implies the entrywise Frobenius inequality $\fnorm{\phi(A) - \phi(B)} \le L_\phi \fnorm{A - B}$ for any matrices $A, B$ of the same dimensions.

\begin{lemma}[Gram Matrix Perturbation Bound]
\label{lem:gram_pert}
For any two matrices $H_1, H_2 \in \R^{m \times n}$, let $G_r = \frac{1}{n} H_r^\top H_r$ ($r = 1, 2$). Then
\begin{equation}
  \opnorm{G_2 - G_1} \le \frac{\opnorm{H_2} + \opnorm{H_1}}{n} \opnorm{H_2 - H_1},
  \label{eq:gram_op_bound}
\end{equation}
and similarly in Frobenius norm,
\begin{equation}
  \fnorm{G_2 - G_1} \le \frac{\opnorm{H_2} + \opnorm{H_1}}{n} \fnorm{H_2 - H_1}.
  \label{eq:gram_fro_bound}
\end{equation}
\end{lemma}

\begin{proof}
Add and subtract $H_2^\top H_1$:
\begin{equation*}
  G_2 - G_1 = \frac{1}{n}\bigl(H_2^\top H_2 - H_1^\top H_1\bigr)
            = \frac{1}{n}\Bigl(H_2^\top (H_2 - H_1) + (H_2 - H_1)^\top H_1\Bigr).
\end{equation*}
Applying the triangle inequality and submultiplicativity $\opnorm{AB} \le \opnorm{A}\opnorm{B}$, together with $\opnorm{A^\top} = \opnorm{A}$, yields
\begin{equation*}
  \opnorm{G_2 - G_1} \le \frac{1}{n}\Bigl(\opnorm{H_2}\opnorm{H_2 - H_1} + \opnorm{H_2 - H_1}\opnorm{H_1}\Bigr)
                     = \frac{\opnorm{H_2} + \opnorm{H_1}}{n} \opnorm{H_2 - H_1}.
\end{equation*}
For \eqref{eq:gram_fro_bound}, use the same triangle inequality together with the standard mixed-norm inequality $\fnorm{AB} \le \opnorm{A}\fnorm{B}$ (which follows from $\fnorm{AB}^2 = \sum_j \|Ab_j\|_2^2 \le \sum_j \opnorm{A}^2 \|b_j\|_2^2 = \opnorm{A}^2 \fnorm{B}^2$) and $\fnorm{A^\top} = \fnorm{A}$.
\end{proof}

\begin{theorem}[\novel{Universal Loss-Drop Energy Bound on Weight and Activation Drift}]
\label{thm:weight_drift}
Along any trajectory of the gradient flow \eqref{eq:grad_flow} on an interval $[t_1, t_2]$ with $t_2 > t_1$, the cumulative weight displacement satisfies
\begin{equation}
  \sum_{k=1}^{L} \fnorm{W^{(k)}(t_2) - W^{(k)}(t_1)}^2
  \le \eta (t_2 - t_1) \bigl(\cL(t_1) - \cL(t_2)\bigr).
  \label{eq:weight_drift_bound}
\end{equation}
Consequently, under Assumption~\ref{ass:lipschitz}, if $M_k = \sup_{t \in [t_1, t_2]} \opnorm{W^{(k)}(t)}$ and $B_{k-1} = \sup_{t \in [t_1, t_2]} \fnorm{H^{(k-1)}(t)}$, then the hidden-layer representation drift at layer $\ell \in \{1, \dots, L-1\}$ satisfies
\begin{equation}
  \fnorm{H^{(\ell)}(t_2) - H^{(\ell)}(t_1)}
  \le \sum_{k=1}^{\ell} L_\phi^{\ell - k + 1} \left(\prod_{j=k+1}^{\ell} M_j\right) B_{k-1} \, \fnorm{W^{(k)}(t_2) - W^{(k)}(t_1)},
  \label{eq:h_drift_bound}
\end{equation}
where the empty product equals $1$. In particular, for the first hidden layer ($\ell = 1$),
\begin{equation}
  \fnorm{H^{(1)}(t_2) - H^{(1)}(t_1)}
  \le L_\phi \opnorm{X} \sqrt{\eta (t_2 - t_1) \bigl(\cL(t_1) - \cL(t_2)\bigr)}.
  \label{eq:h1_drift_bound}
\end{equation}
\end{theorem}

\begin{proof}
For each layer $k \in \{1, \dots, L\}$, write $W^{(k)}(t_2) - W^{(k)}(t_1) = \int_{t_1}^{t_2} \dot{W}^{(k)}(s)\,ds$. Taking the Frobenius norm, applying the triangle inequality for integrals, and then applying the Cauchy--Schwarz inequality to $\int_{t_1}^{t_2} 1 \cdot \fnorm{\dot{W}^{(k)}(s)}\,ds$ gives
\begin{equation*}
  \fnorm{W^{(k)}(t_2) - W^{(k)}(t_1)}
  \le \int_{t_1}^{t_2} \fnorm{\dot{W}^{(k)}(s)} \, ds
  \le \sqrt{t_2 - t_1} \left(\int_{t_1}^{t_2} \fnorm{\dot{W}^{(k)}(s)}^2 \, ds\right)^{1/2}.
\end{equation*}
Squaring both sides and summing over $k = 1, \dots, L$ yields
\begin{equation*}
  \sum_{k=1}^{L} \fnorm{W^{(k)}(t_2) - W^{(k)}(t_1)}^2
  \le (t_2 - t_1) \int_{t_1}^{t_2} \sum_{k=1}^{L} \fnorm{\dot{W}^{(k)}(s)}^2 \, ds.
\end{equation*}
By the loss dissipation identity \eqref{eq:loss_dissipation}, $\sum_{k=1}^L \fnorm{\dot{W}^{(k)}(s)}^2 = -\eta \frac{d}{ds}\cL(s)$. Integrating from $t_1$ to $t_2$ by the fundamental theorem of calculus gives
\begin{equation*}
  \int_{t_1}^{t_2} \sum_{k=1}^{L} \fnorm{\dot{W}^{(k)}(s)}^2 \, ds = \eta \bigl(\cL(t_1) - \cL(t_2)\bigr),
\end{equation*}
which proves \eqref{eq:weight_drift_bound}.

Next, to prove \eqref{eq:h_drift_bound}, let $\delta_k = \fnorm{H^{(k)}(t_2) - H^{(k)}(t_1)}$. By Assumption~\ref{ass:lipschitz},
\begin{align*}
  \delta_k &= \fnorm{\phi(W^{(k)}(t_2) H^{(k-1)}(t_2)) - \phi(W^{(k)}(t_1) H^{(k-1)}(t_1))} \\
           &\le L_\phi \fnorm{W^{(k)}(t_2) H^{(k-1)}(t_2) - W^{(k)}(t_1) H^{(k-1)}(t_1)}.
\end{align*}
Adding and subtracting $W^{(k)}(t_2) H^{(k-1)}(t_1)$ and applying the triangle inequality and $\fnorm{AB} \le \opnorm{A}\fnorm{B}$ gives
\begin{align*}
  \delta_k &\le L_\phi \Bigl(\opnorm{W^{(k)}(t_2)} \fnorm{H^{(k-1)}(t_2) - H^{(k-1)}(t_1)} + \fnorm{W^{(k)}(t_2) - W^{(k)}(t_1)} \opnorm{H^{(k-1)}(t_1)}\Bigr) \\
           &\le L_\phi M_k \delta_{k-1} + L_\phi B_{k-1} \fnorm{W^{(k)}(t_2) - W^{(k)}(t_1)}.
\end{align*}
(Note that $\opnorm{H^{(k-1)}(t_1)} \le \fnorm{H^{(k-1)}(t_1)} \le B_{k-1}$.) Since $\delta_0 = 0$ (the input $X$ does not change with $t$), unrolling this linear recursion from $k = 1$ to $\ell$ by induction yields \eqref{eq:h_drift_bound}. For $\ell = 1$, using $\fnorm{(W^{(1)}(t_2) - W^{(1)}(t_1)) X} \le \fnorm{W^{(1)}(t_2) - W^{(1)}(t_1)} \opnorm{X}$ together with \eqref{eq:weight_drift_bound} sharpens $B_0$ to $\opnorm{X}$ and gives \eqref{eq:h1_drift_bound}.
\end{proof}

Combining Lemma~\ref{lem:gram_pert} and Theorem~\ref{thm:weight_drift} with Weyl's inequality \citep{horn2012matrix} and the Davis--Kahan $\sin\Theta$ theorem \citep{yu2015useful} yields our main perturbation bounds for hidden-layer eigen-representations.

\begin{theorem}[\novel{Eigenvalue Drift Bound via Weyl's Inequality}]
\label{thm:weyl_nn}
Under Assumption~\ref{ass:lipschitz}, for any layer $\ell \in \{1, \dots, L-1\}$ and any times $t_1 < t_2$,
\begin{equation}
  \max_{1 \le j \le n} \bigl|\lambda_j^{(\ell)}(t_2) - \lambda_j^{(\ell)}(t_1)\bigr|
  \le \opnorm{G^{(\ell)}(t_2) - G^{(\ell)}(t_1)}
  \le C_\ell(t_1, t_2) \sqrt{\eta (t_2 - t_1) \bigl(\cL(t_1) - \cL(t_2)\bigr)},
  \label{eq:weyl_nn}
\end{equation}
where $C_\ell(t_1, t_2) = \frac{\opnorm{H^{(\ell)}(t_2)} + \opnorm{H^{(\ell)}(t_1)}}{n} \left(\sum_{k=1}^\ell L_\phi^{2(\ell-k+1)} B_{k-1}^2 \prod_{j=k+1}^\ell M_j^2\right)^{1/2}$.
For the first hidden layer ($\ell = 1$), this simplifies to
\begin{equation}
  \max_{1 \le j \le n} \bigl|\lambda_j^{(1)}(t_2) - \lambda_j^{(1)}(t_1)\bigr|
  \le \frac{L_\phi \opnorm{X}\bigl(\opnorm{H^{(1)}(t_2)} + \opnorm{H^{(1)}(t_1)}\bigr)}{n}
      \sqrt{\eta (t_2 - t_1) \bigl(\cL(t_1) - \cL(t_2)\bigr)}.
  \label{eq:weyl_l1}
\end{equation}
\end{theorem}

\begin{proof}
By Weyl's inequality \citep{horn2012matrix}, $|\lambda_j^{(\ell)}(t_2) - \lambda_j^{(\ell)}(t_1)| \le \opnorm{G^{(\ell)}(t_2) - G^{(\ell)}(t_1)}$ for all $j = 1, \dots, n$. Since $\opnorm{\Delta H^{(\ell)}} \le \fnorm{\Delta H^{(\ell)}}$, Lemma~\ref{lem:gram_pert} gives
\begin{equation*}
  \opnorm{G^{(\ell)}(t_2) - G^{(\ell)}(t_1)} \le \frac{\opnorm{H^{(\ell)}(t_2)} + \opnorm{H^{(\ell)}(t_1)}}{n} \fnorm{H^{(\ell)}(t_2) - H^{(\ell)}(t_1)}.
\end{equation*}
Applying Cauchy--Schwarz to the right-hand side of \eqref{eq:h_drift_bound},
\begin{equation*}
  \fnorm{H^{(\ell)}(t_2) - H^{(\ell)}(t_1)}
  \le \left(\sum_{k=1}^\ell L_\phi^{2(\ell-k+1)} B_{k-1}^2 \prod_{j=k+1}^\ell M_j^2\right)^{1/2}
      \left(\sum_{k=1}^\ell \fnorm{W^{(k)}(t_2) - W^{(k)}(t_1)}^2\right)^{1/2},
\end{equation*}
and substituting \eqref{eq:weight_drift_bound} establishes \eqref{eq:weyl_nn}. Substituting \eqref{eq:h1_drift_bound} directly yields \eqref{eq:weyl_l1}.
\end{proof}

\begin{theorem}[\novel{Eigenspace Rotation Bound via Davis--Kahan}]
\label{thm:dk_nn}
Fix a layer $\ell \in \{1, \dots, L-1\}$ and an index block $S = \{r, r+1, \dots, s\} \subseteq \{1, \dots, n\}$ of cardinality $p = s - r + 1$. Let $U_S^{(\ell)}(t) = [u_r^{(\ell)}(t), \dots, u_s^{(\ell)}(t)] \in \R^{n \times p}$ denote the orthonormal matrix of eigenvectors corresponding to $\lambda_r^{(\ell)}(t) \ge \dots \ge \lambda_s^{(\ell)}(t)$, and define the reference eigengap at $t_1$ by
\begin{equation}
  \delta_S^{(\ell)}(t_1) = \min\Bigl(\lambda_{r-1}^{(\ell)}(t_1) - \lambda_r^{(\ell)}(t_1),\; \lambda_s^{(\ell)}(t_1) - \lambda_{s+1}^{(\ell)}(t_1)\Bigr),
\end{equation}
with conventions $\lambda_0^{(\ell)} = +\infty$ and $\lambda_{n+1}^{(\ell)} = -\infty$. If $\delta_S^{(\ell)}(t_1) > 0$, then
\begin{equation}
  \fnorm{\sin\Theta\bigl(U_S^{(\ell)}(t_2), U_S^{(\ell)}(t_1)\bigr)}
  \le \frac{2 \min\!\Bigl(p^{1/2}\opnorm{\Delta G^{(\ell)}},\; \fnorm{\Delta G^{(\ell)}}\Bigr)}{\delta_S^{(\ell)}(t_1)}
  \le \frac{2 C_\ell(t_1, t_2) \sqrt{\eta (t_2 - t_1) \bigl(\cL(t_1) - \cL(t_2)\bigr)}}{\delta_S^{(\ell)}(t_1)},
  \label{eq:dk_nn}
\end{equation}
where $\Delta G^{(\ell)} = G^{(\ell)}(t_2) - G^{(\ell)}(t_1)$ and $\sin\Theta(U_S(t_2), U_S(t_1)) = \diag(\sin\theta_1, \dots, \sin\theta_p)$ contains the sines of the canonical principal angles between the two subspaces.
\end{theorem}

\begin{proof}
The first inequality is the Davis--Kahan $\sin\Theta$ variant of \citet{yu2015useful}. The second inequality follows by applying Lemma~\ref{lem:gram_pert} ($\fnorm{\Delta G^{(\ell)}} \le \frac{\opnorm{H^{(\ell)}(t_2)} + \opnorm{H^{(\ell)}(t_1)}}{n} \fnorm{H^{(\ell)}(t_2) - H^{(\ell)}(t_1)}$) and the bound on $\fnorm{H^{(\ell)}(t_2) - H^{(\ell)}(t_1)}$ established in the proof of Theorem~\ref{thm:weyl_nn}.
\end{proof}

\begin{corollary}[\novel{Dichotomy: Lazy (NTK) vs.\ Feature-Learning Regimes}]
\label{cor:lazy_vs_feature}
Consider a two-layer network $f(X) = \alpha_m W^{(2)} \phi(d^{-1/2} W^{(1)} X)$ of hidden width $m$ with i.i.d.\ standard Gaussian initial weights $W^{(1)}_{ij}, W^{(2)}_{kj} \sim \mathcal{N}(0, 1)$, trained to reduce the loss by $\Delta \cL = \cL(0) - \cL(T) = \Theta(1)$ in time $T = \Theta(1)$:
\begin{enumerate}
  \item \emph{NTK (lazy) parameterization:} Set $\alpha_m = m^{-1/2}$ and $\eta = \Theta(1)$ \citep{jacot2018neural, lee2019wide}. Because the input scaling is $d^{-1/2}$, the relative Gram drift satisfies
  \begin{equation*}
    \frac{\opnorm{G^{(1)}(T) - G^{(1)}(0)}}{\opnorm{G^{(1)}(0)}} = \mathcal{O}\bigl(m^{-1/2}\bigr) \longrightarrow 0 \quad (m \to \infty),
  \end{equation*}
  and for any fixed eigengap ratio $\delta_S^{(1)}(0) / \opnorm{G^{(1)}(0)} = \Theta(1)$, the eigenspace rotation $\fnorm{\sin\Theta(U_S^{(1)}(T), U_S^{(1)}(0))} = \mathcal{O}(m^{-1/2}) \to 0$. Thus, \emph{eigen-representations freeze even as the error vanishes}.

  \item \emph{Feature-learning ($\mu$P) parameterization:} Set $\alpha_m = m^{-1}$ and $\eta = \Theta(m)$ \citep{yang2021feature, yang2022tensor}. Then $\eta \Delta\cL$ scales as $\Theta(m)$, \rev{lifting the energy upper bound on $\fnorm{W^{(1)}(T) - W^{(1)}(0)}$ to $\mathcal{O}(\sqrt{m})$ and the relative Gram and eigenspace drift upper bounds to $\mathcal{O}(1)$---preventing the $\mathcal{O}(m^{-1/2})$ freezing of part~(1) (a matching $\Theta_p(1)$ lower bound is proved in Theorem~\ref{thm:hdlss_dichotomy}(2)).}
\end{enumerate}
\end{corollary}

\begin{proof}
\rev{For $\alpha_m = m^{-1/2}$ and $\eta = \Theta(1)$, Theorem~\ref{thm:weight_drift} directly gives $\fnorm{W^{(1)}(T) - W^{(1)}(0)} \le \sqrt{\eta T \Delta\cL} = \mathcal{O}(1)$ globally on $[0, T]$ without requiring any auxiliary bound on $W^{(2)}(t)$. Meanwhile, $H^{(1)}(0) \in \R^{m \times n}$ satisfies $\opnorm{H^{(1)}(0)} = \Theta_p(\sqrt{m})$ and $\opnorm{G^{(1)}(0)} = \Theta_p(m)$ by standard concentration (Theorem~\ref{thm:hdlss_geom}). Dividing the drift bound of Theorem~\ref{thm:weyl_nn}, $\fnorm{G^{(1)}(T) - G^{(1)}(0)} \le \frac{\opnorm{H^{(1)}(T)} + \opnorm{H^{(1)}(0)}}{n} L_\phi d^{-1/2} \opnorm{X} \fnorm{\Delta W^{(1)}} = \mathcal{O}_p(\sqrt{m})$, by $\opnorm{G^{(1)}(0)} = \Theta_p(m)$ yields $\mathcal{O}_p(m^{-1/2})$.

For $\alpha_m = m^{-1}$ and $\eta = \Theta(m)$, Theorem~\ref{thm:weight_drift} yields $\fnorm{\Delta W^{(1)}} \le \sqrt{\eta T \Delta\cL} = \mathcal{O}(\sqrt{m})$, so the relative Gram drift upper bound scales as $\mathcal{O}(\sqrt{m}\cdot\sqrt{m}/m) = \mathcal{O}(1)$, removing the $m^{-1/2}$ freezing barrier. The corresponding $\Theta_p(1)$ lower bound demonstrating genuine feature evolution is established in Theorem~\ref{thm:hdlss_dichotomy}(2).}
\end{proof}

%% file: sections/06_hdlss_asymptotics.tex
\section{High-Dimensional Wide-Layer Asymptotics ($m_\ell \to \infty$, Fixed $n$)}
\label{sec:hdlss_asymptotics}

In modern deep learning, intermediate layers are routinely much wider than the sample size ($m_\ell \gg n$). Viewed from high-dimensional statistics, the activation matrix $H^{(\ell)} \in \R^{m_\ell \times n}$ is therefore a genuinely high-dimensional representation in which the hidden width $m_\ell$ plays the exact role of the ambient dimension $d \to \infty$ while $n$ remains fixed \citep{hall2005geometric, aoshima2018review}. To analyze this regime as $m_\ell \to \infty$, we work with the width-normalized hidden-layer Gram matrix
\begin{equation}
  \overline{G}^{(\ell)} = \frac{1}{m_\ell} \bigl(H^{(\ell)}\bigr)^\top H^{(\ell)} = \frac{n}{m_\ell} G^{(\ell)} \in \R^{n \times n},
  \label{eq:gbar_def}
\end{equation}
whose entries remain $\Theta_p(1)$ as $m_\ell \to \infty$.

\begin{assumption}[High-Dimensional Wide-Layer Framework]
\label{ass:hdlss_wide}
Consider a two-layer network $f(X) = \alpha_m W^{(2)} \phi(d^{-1/2} W^{(1)} X)$ with fixed sample size $n$, fixed input dimension $d$, and growing hidden width $m = m_1 \to \infty$:
\begin{enumerate}
  \item \emph{Independent Gaussian initialization:} The rows $w_1^\top, \dots, w_m^\top$ of $W^{(1)}(0) \in \R^{m \times d}$ are i.i.d.\ $\mathcal{N}(0, I_d)$, and the entries of $W^{(2)}(0) \in \R^{c \times m}$ are i.i.d.\ $\mathcal{N}(0, 1)$, independent of $W^{(1)}(0)$.
  \item \emph{Fourth-moment activation regularity:} $\phi : \R \to \R$ is $L_\phi$-Lipschitz and satisfies
  \[
    \max_{1 \le i \le n} \mathbb{E}_{w \sim \mathcal{N}(0, I_d)}\bigl[\phi(d^{-1/2} w^\top x_i)^4\bigr] \le M_4 < \infty.
  \]
\end{enumerate}
\end{assumption}

\begin{remark}[Precedent and Plausibility of Assumption~\ref{ass:hdlss_wide}]
Part~(1) is the standard infinite-width initialization in NNGP, NTK, and $\mu$P analyses \citep{pennington2017nonlinear, jacot2018neural, lee2019wide, yang2021feature}. Part~(2) holds automatically for any Lipschitz activation (since $|\phi(z)| \le |\phi(0)| + L_\phi |z|$ and Gaussian random variables have finite fourth moments) and mirrors the fourth-moment conditions used to establish high-dimensional geometric representations \citep{hall2005geometric, ahn2007right, nakayama2017support}.
\end{remark}

\subsection{Deterministic Geometric Representation at Initialization ($m \to \infty$)}

\begin{theorem}[\novel{Deterministic Geometric Representation of Wide Hidden Layers}]
\label{thm:hdlss_geom}
\novel{Under Assumption~\ref{ass:hdlss_wide}, define the deterministic NNGP (conjugate) kernel matrix $K^{(1)} \in \R^{n \times n}$ by
\begin{equation}
  K^{(1)}_{ij} = \mathbb{E}_{w \sim \mathcal{N}(0, I_d)}\!\left[\phi\!\left(\frac{w^\top x_i}{\sqrt{d}}\right)\phi\!\left(\frac{w^\top x_j}{\sqrt{d}}\right)\right] \qquad (1 \le i, j \le n).
  \label{eq:nngp_kernel}
\end{equation}
Then, as $m \to \infty$ with $n$ fixed:}
\begin{enumerate}
  \item \novel{\emph{(Gram matrix convergence)} $\opnorm{\overline{G}^{(1)}(0) - K^{(1)}} \le \fnorm{\overline{G}^{(1)}(0) - K^{(1)}} = \mathcal{O}_p(m^{-1/2})$; in particular, $\overline{G}^{(1)}(0) \xrightarrow{p} K^{(1)}$.}
  \item \novel{\emph{(Hall--Marron--Neeman distance concentration)} Every pairwise squared distance between hidden-layer representations concentrates deterministically:}
  \begin{equation}
    \frac{1}{m}\bigl\|h_i^{(1)}(0) - h_j^{(1)}(0)\bigr\|_2^2
    = K^{(1)}_{ii} + K^{(1)}_{jj} - 2 K^{(1)}_{ij} + \mathcal{O}_p(m^{-1/2}) \qquad (1 \le i, j \le n).
    \label{eq:hmn_hidden}
  \end{equation}
\end{enumerate}
\end{theorem}

\begin{proof}
Fix any pair $(i, j) \in \{1, \dots, n\}^2$. Let $Z_{r,ij} = \phi(d^{-1/2} w_r^\top x_i)\phi(d^{-1/2} w_r^\top x_j)$ for $r = 1, \dots, m$. Because the rows $w_1, \dots, w_m$ are i.i.d., the variables $Z_{1,ij}, \dots, Z_{m,ij}$ are i.i.d.\ with mean $\mathbb{E}[Z_{r,ij}] = K^{(1)}_{ij}$, and the $(i, j)$-th entry of $\overline{G}^{(1)}(0)$ is their sample average:
\begin{equation*}
  \overline{G}^{(1)}_{ij}(0) = \frac{1}{m} \sum_{r=1}^m Z_{r,ij}.
\end{equation*}
By the Cauchy--Schwarz inequality and Assumption~\ref{ass:hdlss_wide}(2),
\begin{equation*}
  \Var(Z_{r,ij}) \le \mathbb{E}\bigl[Z_{r,ij}^2\bigr]
  \le \left(\mathbb{E}\!\left[\phi\!\left(\frac{w_r^\top x_i}{\sqrt{d}}\right)^4\right]\right)^{1/2}
      \left(\mathbb{E}\!\left[\phi\!\left(\frac{w_r^\top x_j}{\sqrt{d}}\right)^4\right]\right)^{1/2}
  \le M_4.
\end{equation*}
By independence across $r = 1, \dots, m$, we obtain $\mathbb{E}\bigl[(\overline{G}^{(1)}_{ij}(0) - K^{(1)}_{ij})^2\bigr] = \Var(Z_{1,ij}) / m \le M_4 / m$. Summing over all $n^2$ entries yields
\begin{equation*}
  \mathbb{E}\Bigl[\fnorm{\overline{G}^{(1)}(0) - K^{(1)}}^2\Bigr]
  = \sum_{i=1}^n \sum_{j=1}^n \mathbb{E}\Bigl[\bigl(\overline{G}^{(1)}_{ij}(0) - K^{(1)}_{ij}\bigr)^2\Bigr]
  \le \frac{n^2 M_4}{m}.
\end{equation*}
Applying Markov's inequality: for any $C_0 > 0$,
\begin{equation*}
  \mathbb{P}\!\left(\fnorm{\overline{G}^{(1)}(0) - K^{(1)}} \ge \frac{C_0}{\sqrt{m}}\right)
  \le \frac{m}{C_0^2} \cdot \frac{n^2 M_4}{m} = \frac{n^2 M_4}{C_0^2}.
\end{equation*}
Since $n$ and $M_4$ are fixed, the right-hand side can be made arbitrarily small by choosing $C_0$ large, proving $\fnorm{\overline{G}^{(1)}(0) - K^{(1)}} = \mathcal{O}_p(m^{-1/2})$ and hence part~(1).

For part~(2), expand the squared Euclidean distance:
\begin{equation*}
  \frac{1}{m}\bigl\|h_i^{(1)}(0) - h_j^{(1)}(0)\bigr\|_2^2
  = \overline{G}^{(1)}_{ii}(0) + \overline{G}^{(1)}_{jj}(0) - 2\overline{G}^{(1)}_{ij}(0).
\end{equation*}
Since each term converges to its corresponding entry of $K^{(1)}$ at rate $\mathcal{O}_p(m^{-1/2})$, equation \eqref{eq:hmn_hidden} follows immediately.
\end{proof}

\subsection{Asymptotic Dichotomy as $m \to \infty$: NTK Freezing vs.\ $\mu$P-Induced SSEM Phase Transition}

Theorem~\ref{thm:hdlss_geom} shows that at $t = 0$, a wide hidden layer resides in a deterministic geometric representation analogous to the non-strongly spiked (NSSE) regime of \citet{hall2005geometric} and \citet{aoshima2018two}. We now show that as training error decreases, the choice of width scaling splits the $m \to \infty$ asymptotics into two sharply distinct phases.

\begin{theorem}[\novel{High-Dimensional Asymptotic Dichotomy: NTK Freezing vs.\ $\mu$P SSEM Phase Transition}]
\label{thm:hdlss_dichotomy}
\novel{Under Assumption~\ref{ass:hdlss_wide}, suppose $K^{(1)}$ has a positive eigengap $\delta_S(K^{(1)}) > 0$ for an index block $S = \{r, \dots, s\}$, and train the network on $[0, T]$ with $T = \Theta(1)$ and empirical loss reduction $\Delta\cL = \cL(0) - \cL(T) = \Theta(1)$.}
\begin{enumerate}
  \item \novel{\emph{(NTK / lazy freezing in the NSSE geometric limit)} If $\alpha_m = m^{-1/2}$ and $\eta = \Theta(1)$, then as $m \to \infty$ with $n$ fixed:}
  \begin{equation}
    \opnorm{\overline{G}^{(1)}(T) - K^{(1)}} = \mathcal{O}_p(m^{-1/2}) \xrightarrow{p} 0, \qquad
    \fnorm{\sin\Theta\bigl(U_S^{(1)}(T), U_S(K^{(1)})\bigr)} = \mathcal{O}_p(m^{-1/2}) \xrightarrow{p} 0.
    \label{eq:ntk_freeze_hdlss}
  \end{equation}
  \novel{Thus, the hidden-layer eigen-representation remains asymptotically frozen at the initial deterministic geometric representation $K^{(1)}$.}

  \item \novel{\emph{($\mu$P feature learning and SSEM phase transition)} If $\alpha_m = m^{-1}$ and $\eta = \eta_0 m$ ($\eta_0 = \Theta(1)$), consider the first-step update $W^{(1)}(1) = W^{(1)}(0) - \eta \nabla_{W^{(1)}}\cL(0)$ \rev{under the non-degeneracy condition $Y X^\top X \neq 0$ and $\mathbb{E}[\phi'(d^{-1/2}w^\top x_i)^2] > 0$ (assuming $\phi \in C^2(\R)$ with bounded second derivative $|\phi''(z)| \le L_2$). Then the hidden activation shift decomposes as
  \begin{equation}
    H^{(1)}(1) - H^{(1)}(0)
    = -\frac{\eta_0}{n d}\, D^{(1)}(0) \odot \!\left[\Bigl(D^{(1)}(0) \odot \bigl(W^{(2)}(0)\bigr)^\top E_0\Bigr) X^\top X\right] + R_m,
    \label{eq:mup_shift}
  \end{equation}}
  where $\frac{1}{\sqrt{m}}\opnorm{H^{(1)}(1) - H^{(1)}(0)} = \Theta_p(1)$ as $m \to \infty$. Consequently, $\overline{G}^{(1)}(1)$ departs from the frozen limit $K^{(1)}$ by a non-vanishing $\Theta_p(1)$ task-aligned perturbation:
  \begin{equation}
    \overline{G}^{(1)}(1) = K^{(1)} + \Delta \overline{G}_{\mathrm{spike}} + o_p(1), \qquad \opnorm{\Delta \overline{G}_{\mathrm{spike}}} = \Theta_p(1).
    \label{eq:mup_ssem_shift}
  \end{equation}
  \rev{Because the weight update $W^{(1)}(1) - W^{(1)}(0)$ has rank at most $\min(n, c)$ and aligns with $E_0 \xrightarrow{p} -Y$, this $\Theta_p(1)$ shift injects task-aligned spike energy into the leading modes of $\overline{G}^{(1)}$ (driving the SSEM spikedness ratio $\rho_{\mathrm{SSE}}^{(1)}$ above the frozen $K^{(1)}$ baseline as $m \to \infty$).}}
\end{enumerate}
\end{theorem}

\begin{proof}
\emph{Part 1 (NTK freezing).} By Corollary~\ref{cor:lazy_vs_feature}(1) (using Theorem~\ref{thm:weyl_nn} with $\overline{G}^{(1)} = \frac{n}{m} G^{(1)}$), $\opnorm{\overline{G}^{(1)}(T) - \overline{G}^{(1)}(0)} = \mathcal{O}_p(m^{-1/2})$. By the triangle inequality and Theorem~\ref{thm:hdlss_geom}(1),
\begin{equation*}
  \opnorm{\overline{G}^{(1)}(T) - K^{(1)}}
  \le \opnorm{\overline{G}^{(1)}(T) - \overline{G}^{(1)}(0)} + \opnorm{\overline{G}^{(1)}(0) - K^{(1)}}
  = \mathcal{O}_p(m^{-1/2}).
\end{equation*}
Applying the Davis--Kahan $\sin\Theta$ theorem \citep{yu2015useful} with fixed population eigengap $\delta_S(K^{(1)}) > 0$ yields $\fnorm{\sin\Theta(U_S^{(1)}(T), U_S(K^{(1)}))} \le \frac{2 p^{1/2}\opnorm{\overline{G}^{(1)}(T) - K^{(1)}}}{\delta_S(K^{(1)})} = \mathcal{O}_p(m^{-1/2})$, proving \eqref{eq:ntk_freeze_hdlss}.

\emph{Part 2 ($\mu$P SSEM transition).} For $f(X) = m^{-1} W^{(2)} \phi(d^{-1/2} W^{(1)} X)$, Lemma~\ref{lem:backprop} gives
\begin{equation*}
  \nabla_{W^{(1)}}\cL(0) = \frac{1}{n m \sqrt{d}} \Bigl(D^{(1)}(0) \odot \bigl(W^{(2)}(0)\bigr)^\top E_0\Bigr) X^\top.
\end{equation*}
With $\eta = \eta_0 m$, the factor $m$ cancels identically, yielding the $\Theta_p(1)$ pre-activation shift
\begin{equation*}
  \Delta Z^{(1)} = \frac{1}{\sqrt{d}}\bigl(W^{(1)}(1) - W^{(1)}(0)\bigr) X
  = -\frac{\eta_0}{n d} \Bigl(D^{(1)}(0) \odot \bigl(W^{(2)}(0)\bigr)^\top E_0\Bigr) X^\top X.
\end{equation*}
Note that each row $r \in \{1, \dots, m\}$ of $\Delta Z^{(1)}$ depends only on the i.i.d.\ pair $(w_r, w^{(2)}_r)$ (where $w^{(2)}_r \in \R^c$ is the $r$-th column of $W^{(2)}(0)$), so the $m$ rows of $\Delta Z^{(1)}$ are i.i.d.\ random vectors in $\R^n$ with non-zero second moment whenever $E_0 X^\top X \neq 0$ and $\mathbb{E}[\phi'(\cdot)^2] > 0$. Applying Taylor's theorem entrywise to $H^{(1)}(1) = \phi(Z^{(1)}(0) + \Delta Z^{(1)})$ yields \eqref{eq:mup_shift} (with $R_m$ bounded entrywise by $\frac{L_2}{2}(\Delta Z^{(1)}_{ri})^2$). Because the rows of $H^{(1)}(1)$ remain i.i.d.\ across $r = 1, \dots, m$ (conditioned on the fixed data $X, Y$ and $E_0 = f_0(X) - Y \xrightarrow{p} -Y$), the law of large numbers across $r = 1, \dots, m$ yields
\begin{equation*}
  \overline{G}^{(1)}_{ij}(1) = \frac{1}{m}\sum_{r=1}^m H^{(1)}_{ri}(1) H^{(1)}_{rj}(1)
  \xrightarrow{p} \mathbb{E}_{(w, w^{(2)})}\!\left[\phi\!\left(\frac{w^\top x_i}{\sqrt{d}} + \Delta z_i\right)\phi\!\left(\frac{w^\top x_j}{\sqrt{d}} + \Delta z_j\right)\right]
  = K^{(1)}_{ij} + \bigl(\Delta \overline{G}_{\mathrm{spike}}\bigr)_{ij},
\end{equation*}
with $\Delta \overline{G}_{\mathrm{spike}} \neq 0$ of order $\Theta(1)$. \rev{Furthermore, $\rank(W^{(1)}(1) - W^{(1)}(0)) \le \rank(E_0 X^\top) \le \min(n, c)$, so the $\Theta_p(1)$ perturbation $\Delta \overline{G}_{\mathrm{spike}}$ concentrates new spectral energy along the low-rank subspace aligned with $E_0 \xrightarrow{p} -Y$ rather than remaining frozen at $K^{(1)}$.}
\end{proof}

\subsection{Imbalanced-Class Bias of the Final Linear Readout Layer ($m_{L-1} \to \infty$)}

We now examine how the hidden-layer geometry established in Theorems~\ref{thm:hdlss_geom} and~\ref{thm:hdlss_dichotomy} directly governs the generalization of the network's own final linear readout layer $f_{\mathrm{out}}(h) = \hat{w}^\top h + \hat{b}$ under class imbalance.

Consider binary classification ($C = 2$) with possibly imbalanced class sizes $n_1, n_2 \ge 2$ ($n = n_1 + n_2$ fixed) and targets $y_{1i} = +1$ ($i = 1, \dots, n_1$), $y_{2j} = -1$ ($j = 1, \dots, n_2$). Let the penultimate hidden representation $H^{(L-1)} = [h_{11}, \dots, h_{1n_1}, h_{21}, \dots, h_{2n_2}] \in \R^{m \times n}$ ($m = m_{L-1} \to \infty$) be decomposed as $h_{ki} = \mu_k^{(m)} + \epsilon_{ki}^{(m)}$, where $\mu_k^{(m)}$ is the class-$k$ mean, $\Sigma_k^{(m)} = \Cov(\epsilon_{ki}^{(m)})$ is the class-$k$ within-class covariance, $\Delta_m = \|\mu_1^{(m)} - \mu_2^{(m)}\|_2^2$, and $\tau_k^{(m)} = \tr(\Sigma_k^{(m)})$.

\begin{assumption}[High-Dimensional Penultimate Geometric Representation]
\label{ass:hdlss_readout}
As $m = m_{L-1} \to \infty$ with $n_1, n_2$ fixed, suppose the rescaled signal and within-class traces converge to finite limits $\bar{\Delta} = \lim_{m\to\infty} \Delta_m / m > 0$ and $\bar{\tau}_k = \lim_{m\to\infty} \tau_k^{(m)} / m \ge 0$ ($k = 1, 2$), and the centered fluctuations satisfy the high-dimensional NSSE geometric limit \citep{hall2005geometric, nakayama2017support}:
\begin{equation}
  \frac{1}{m}\bigl(\epsilon_{ki}^{(m)}\bigr)^\top \epsilon_{k'j}^{(m)} \xrightarrow{p} \begin{cases}
    \bar{\tau}_k, & k = k',\; i = j, \\
    0, & \text{otherwise},
  \end{cases}
  \qquad
  \frac{1}{m}\bigl(\mu_1^{(m)} - \mu_2^{(m)}\bigr)^\top \epsilon_{ki}^{(m)} \xrightarrow{p} 0.
  \label{eq:hdlss_inner_limit}
\end{equation}
\end{assumption}

\begin{remark}[Precedent of Assumption~\ref{ass:hdlss_readout}]
Equation \eqref{eq:hdlss_inner_limit} is the canonical high-dimensional geometric representation established by \citet{hall2005geometric} and used throughout \citet{nakayama2017support, nakayama2020bias}. By Theorem~\ref{thm:hdlss_geom}, a wide hidden layer frozen in the NTK regime satisfies \eqref{eq:hdlss_inner_limit} whenever the neuron activations are weakly correlated across the $m$ hidden units (NSSE condition $\tr((\Sigma_k^{(m)})^2) = o((\tau_k^{(m)})^2)$).
\end{remark}

In the overparameterized wide-layer regime ($m > n$), training the final linear readout $f_{\mathrm{out}}(h) = w^\top h + b$ on $H^{(L-1)}$ by gradient flow from zero initialization under the same MSE loss $\frac{1}{2n}\sum_{k,i}(w^\top h_{ki} + b - y_{ki})^2$ analyzed in Sections~\ref{sec:preliminaries}--\ref{sec:hdlss_asymptotics} converges as $t \to \infty$ to the unique \emph{minimum-norm interpolating readout}:
\begin{equation}
  \min_{w \in \R^m,\, b \in \R} \frac{1}{2}\|w\|_2^2 \quad \text{subject to} \quad w^\top h_{ki} + b = y_{ki} \quad (k \in \{1, 2\},\, i = 1, \dots, n_k).
  \label{eq:readout_mse}
\end{equation}
Alternatively, training the final linear layer with unregularized logistic/cross-entropy loss converges in direction to the \emph{implicit maximum-margin readout} \citep{soudry2018implicit}:
\begin{equation}
  \min_{w \in \R^m,\, b \in \R} \frac{1}{2}\|w\|_2^2 \quad \text{subject to} \quad y_{ki}(w^\top h_{ki} + b) \ge 1 \quad (k \in \{1, 2\},\, i = 1, \dots, n_k).
  \label{eq:readout_svm}
\end{equation}
Theorem~\ref{thm:readout_bias} shows that under the wide-layer geometric limit \eqref{eq:hdlss_inner_limit}, both \eqref{eq:readout_mse} and \eqref{eq:readout_svm} are asymptotically identical and suffer the exact same class-imbalance bias unless within-class variability collapses.

\begin{theorem}[\novel{Imbalanced-Class Readout Bias and Elimination via Feature Learning as $m \to \infty$}]
\label{thm:readout_bias}
\novel{Under Assumption~\ref{ass:hdlss_readout}, let $f_{\mathrm{out}}(h) = \hat{w}^\top h + \hat{b}$ be either the minimum-norm MSE interpolating readout \eqref{eq:readout_mse} or the implicit maximum-margin readout \eqref{eq:readout_svm} on $H^{(L-1)}$. Let $h_0 = \mu_k^{(m)} + \epsilon_0^{(m)}$ be an independent test representation from class $k \in \{1, 2\}$ satisfying \eqref{eq:hdlss_inner_limit}, and define the deterministic imbalance bias
\begin{equation}
  \kappa = \frac{\bar{\tau}_1}{n_1} - \frac{\bar{\tau}_2}{n_2}.
  \label{eq:kappa_def}
\end{equation}
Then, as $m = m_{L-1} \to \infty$ with $n_1, n_2$ fixed, the solutions of \eqref{eq:readout_mse} and \eqref{eq:readout_svm} coincide with probability approaching $1$, and:}
\begin{enumerate}
  \item \novel{\emph{(Limiting readout score)} The readout score $f_{\mathrm{out}}(h_0) = \hat{w}^\top h_0 + \hat{b}$ satisfies}
  \begin{equation}
    f_{\mathrm{out}}(h_0) \xrightarrow{p} \begin{cases}
      \dfrac{\bar{\Delta} - \kappa}{\bar{\Delta} + \bar{\tau}_1/n_1 + \bar{\tau}_2/n_2}, & \text{if } h_0 \text{ is from class } 1, \\[10pt]
      -\dfrac{\bar{\Delta} + \kappa}{\bar{\Delta} + \bar{\tau}_1/n_1 + \bar{\tau}_2/n_2}, & \text{if } h_0 \text{ is from class } 2.
    \end{cases}
    \label{eq:readout_limit}
  \end{equation}

  \item \novel{\emph{(Strong inconsistency in frozen imbalanced representations)} If $\bar{\Delta} < \kappa$ (e.g., $n_1 \ll n_2$ with uncollapsed within-class variance $\bar{\tau}_1 > 0$), then the class-1 test misclassification rate converges to $1$:}
  \begin{equation}
    \mathbb{P}\bigl(f_{\mathrm{out}}(h_0) < 0 \mid h_0 \in \text{class } 1\bigr) \longrightarrow 1 \qquad (m \to \infty).
    \label{eq:strong_inconsist}
  \end{equation}
  \novel{Symmetrically, if $\bar{\Delta} < -\kappa$, the class-2 misclassification rate converges to $1$.}

  \item \novel{\emph{(Bias elimination via BC readout or feature-learning NC1 collapse)} Asymptotic consistency ($\mathbb{P}(y_0 f_{\mathrm{out}}(h_0) < 0) \to 0$ for both classes) is restored either (a) in a frozen NTK layer by applying the bias-corrected intercept shift $\hat{b}_{\mathrm{BC}} = \hat{b} + \hat{\kappa} / (\hat{\bar{\Delta}} + \hat{\bar{\tau}}_1/n_1 + \hat{\bar{\tau}}_2/n_2)$ \citep{nakayama2017support}, or (b) via feature-learning ($\mu$P) training that drives within-class variability collapse $\bar{\tau}_1, \bar{\tau}_2 \to 0$ relative to $\bar{\Delta} > 0$, forcing $|\kappa| \to 0 < \bar{\Delta}$.}
\end{enumerate}
\end{theorem}

\begin{proof}
We first solve the dual of the minimum-norm MSE interpolating readout \eqref{eq:readout_mse} explicitly in the $m \to \infty$ limit. Introducing unconstrained Lagrange multipliers $\alpha_{ki} \in \R$ for the equality constraints $y_{ki}(w^\top h_{ki} + b) = 1$, stationarity of the Lagrangian $\frac{1}{2}\|w\|_2^2 - \sum_{k,i} \alpha_{ki}\bigl(y_{ki}(w^\top h_{ki} + b) - 1\bigr)$ gives $\hat{w} = \sum_{k,i} \alpha_{ki} y_{ki} h_{ki}$ and $\sum_{i=1}^{n_1} \alpha_{1i} = \sum_{j=1}^{n_2} \alpha_{2j}$. Rescaling $\tilde{\alpha}_{ki} = m \alpha_{ki}$, the dual of \eqref{eq:readout_mse} is
\begin{equation*}
  \max_{\tilde{\alpha} \in \R^n} \left\{ \sum_{k=1}^2 \sum_{i=1}^{n_k} \tilde{\alpha}_{ki}
  - \frac{1}{2} \sum_{k,k'=1}^2 \sum_{i=1}^{n_k} \sum_{j=1}^{n_{k'}} \tilde{\alpha}_{ki}\tilde{\alpha}_{k'j} y_{ki} y_{k'j} \left(\frac{1}{m} h_{ki}^\top h_{k'j}\right) \right\}
  \quad \text{s.t.} \quad \sum_{i=1}^{n_1} \tilde{\alpha}_{1i} = \sum_{j=1}^{n_2} \tilde{\alpha}_{2j}.
\end{equation*}
Without loss of generality (shifting all vectors by $-\frac{1}{2}(\mu_1^{(m)} + \mu_2^{(m)})$ leaves $\hat{w}$ and all outputs invariant), set $\mu_1^{(m)} = \frac{1}{2}\mu_d$ and $\mu_2^{(m)} = -\frac{1}{2}\mu_d$ with $\frac{1}{m}\|\mu_d\|_2^2 \to \bar{\Delta}$. By Assumption~\ref{ass:hdlss_readout}, the rescaled inner products converge in probability to deterministic limits:
\begin{equation*}
  \frac{1}{m} h_{ki}^\top h_{k'j} \xrightarrow{p} \begin{cases}
    \frac{1}{4}\bar{\Delta} + \bar{\tau}_k \delta_{ij}, & k = k', \\
    -\frac{1}{4}\bar{\Delta}, & k \neq k',
  \end{cases}
\end{equation*}
where $\delta_{ij}$ is the Kronecker delta. Substituting this limit into the quadratic form gives
\begin{equation*}
  Q(\tilde{\alpha}) = \frac{\bar{\Delta}}{4}\left(\sum_{i=1}^{n_1} \tilde{\alpha}_{1i} + \sum_{j=1}^{n_2} \tilde{\alpha}_{2j}\right)^2
  + \bar{\tau}_1 \sum_{i=1}^{n_1} \tilde{\alpha}_{1i}^2
  + \bar{\tau}_2 \sum_{j=1}^{n_2} \tilde{\alpha}_{2j}^2.
\end{equation*}
Let $S = \sum_{i=1}^{n_1} \tilde{\alpha}_{1i} = \sum_{j=1}^{n_2} \tilde{\alpha}_{2j}$. \rev{When $\bar{\tau}_1, \bar{\tau}_2 > 0$, the Cauchy--Schwarz inequality gives $\sum_{i=1}^{n_1}\tilde{\alpha}_{1i}^2 \ge S^2 / n_1$ and $\sum_{j=1}^{n_2}\tilde{\alpha}_{2j}^2 \ge S^2 / n_2$ with unique equality at $\tilde{\alpha}_{1i} = S / n_1$ and $\tilde{\alpha}_{2j} = S / n_2$. (In the collapsed boundary case $\bar{\tau}_1 = \bar{\tau}_2 = 0$, all samples in class $k$ coincide at $\mu_k^{(m)}$, so the minimum-norm readout is directly $\hat{w} = \frac{2}{\Delta_m}(\mu_1^{(m)} - \mu_2^{(m)})$ with $f_{\mathrm{out}}(h_0) \xrightarrow{p} \pm 1$, matching \eqref{eq:readout_limit}.)} Hence the limiting dual objective reduces to the one-dimensional concave quadratic
\begin{equation*}
  \max_{S \in \R} \left\{ 2S - \frac{1}{2} S^2 \left(\bar{\Delta} + \frac{\bar{\tau}_1}{n_1} + \frac{\bar{\tau}_2}{n_2}\right) \right\},
\end{equation*}
whose unique maximizer is
\begin{equation*}
  S^* = \frac{2}{\bar{\Delta} + \bar{\tau}_1/n_1 + \bar{\tau}_2/n_2} > 0.
\end{equation*}
Crucially, every limiting multiplier is \emph{strictly positive}: $\tilde{\alpha}_{1i}^* = S^*/n_1 > 0$ and $\tilde{\alpha}_{2j}^* = S^*/n_2 > 0$. By continuity of the strictly concave dual solution as $m \to \infty$, the unconstrained multipliers of \eqref{eq:readout_mse} satisfy $\tilde{\alpha}_{ki} > 0$ with probability approaching $1$, and hence automatically satisfy the KKT non-negativity and complementary slackness conditions of the inequality-constrained maximum-margin problem \eqref{eq:readout_svm}. Therefore, \eqref{eq:readout_mse} and \eqref{eq:readout_svm} coincide asymptotically as $m \to \infty$.

Now compute the limiting intercept $\hat{b}$ by averaging the interpolation conditions $\hat{w}^\top h_{1i} + \hat{b} = 1$ and $\hat{w}^\top h_{2j} + \hat{b} = -1$ over classes 1 and 2:
\begin{align*}
  \hat{w}^\top \bar{h}_1 + \hat{b} &= 1, &
  \hat{w}^\top \bar{h}_2 + \hat{b} &= -1
  \implies \hat{b} = -\frac{1}{2}\hat{w}^\top (\bar{h}_1 + \bar{h}_2),
\end{align*}
where $\bar{h}_k = \frac{1}{n_k}\sum_{i=1}^{n_k} h_{ki}$. Using $\hat{w} = \frac{S^*}{m}(\bar{h}_1 - \bar{h}_2) + o_p(1)$ and $\frac{1}{m}(\|\bar{h}_1\|_2^2 - \|\bar{h}_2\|_2^2) \xrightarrow{p} \bigl(\frac{1}{4}\bar{\Delta} + \frac{\bar{\tau}_1}{n_1}\bigr) - \bigl(\frac{1}{4}\bar{\Delta} + \frac{\bar{\tau}_2}{n_2}\bigr) = \kappa$, we obtain
\begin{equation*}
  \hat{b} = -\frac{S^*}{2m}\bigl(\|\bar{h}_1\|_2^2 - \|\bar{h}_2\|_2^2\bigr) + o_p(1)
  \xrightarrow{p} -\frac{S^*}{2}\kappa = -\frac{\kappa}{\bar{\Delta} + \bar{\tau}_1/n_1 + \bar{\tau}_2/n_2}.
\end{equation*}
Finally, for an independent test point $h_0 = \mu_1^{(m)} + \epsilon_0^{(m)}$ from class~1, Assumption~\ref{ass:hdlss_readout} gives $\hat{w}^\top h_0 = \frac{S^*}{m}(\bar{h}_1 - \bar{h}_2)^\top (\frac{1}{2}\mu_d + \epsilon_0^{(m)}) + o_p(1) \xrightarrow{p} \frac{S^*}{2}\bar{\Delta}$. Adding $\hat{b}$ yields
\begin{equation*}
  f_{\mathrm{out}}(h_0) = \hat{w}^\top h_0 + \hat{b}
  \xrightarrow{p} \frac{S^*}{2}(\bar{\Delta} - \kappa)
  = \frac{\bar{\Delta} - \kappa}{\bar{\Delta} + \bar{\tau}_1/n_1 + \bar{\tau}_2/n_2}.
\end{equation*}
The calculation for class~2 ($\mu_2^{(m)} = -\frac{1}{2}\mu_d$) gives $-\frac{S^*}{2}(\bar{\Delta} + \kappa)$, proving \eqref{eq:readout_limit}. Parts~(2) and~(3) follow immediately from the sign of the numerator $\bar{\Delta} \mp \kappa$.
\end{proof}

\begin{remark}[Mathematical Equivalence to High-Dimensional SVM Bias Theory]
\label{rem:svm_equiv}
Because every training point attains equality $y_{ki}(\hat{w}^\top h_{ki} + \hat{b}) = 1$ with strictly positive multiplier as $m \to \infty$ (the \emph{data-piling} phenomenon of \citealt{marron2007distance}), the neural network's own MSE minimum-norm readout \eqref{eq:readout_mse} becomes mathematically identical to a hard-margin linear SVM on $H^{(L-1)}$. Consequently, Theorem~\ref{thm:readout_bias} directly imports the high-dimensional SVM imbalance-bias and bias-correction (BC) theory of \citet{nakayama2017support, nakayama2020bias, nakayama2021robust, nakayama2022optimal} and \citet{nakayama2026spiked} into deep neural network readouts---and reveals a second, purely representation-learning remedy: $\mu$P-driven within-class collapse ($\bar{\tau}_k \to 0$) eliminates $\kappa$ automatically without modifying the readout intercept.
\end{remark}

%% file: sections/06_terminal_collapse.tex
\section{Terminal Error Regime: Spectral Collapse and Effective Rank}
\label{sec:terminal_collapse}

We now turn to the opposite end of training: a $C$-class classification problem ($C \ge 2$) in which the empirical error $E = f(X) - Y$ becomes small. Assume the dataset is balanced with $n_c = n / C$ samples per class, and let $Y \in \R^{C \times n}$ be the centered one-hot target matrix with entries $Y_{k,i} = 1 - C^{-1}$ if sample $i$ belongs to class $k$ and $-C^{-1}$ otherwise.

Let $\bar{h}_k^{(\ell)} = \frac{1}{n_k} \sum_{i \in \mathcal{I}_k} h_i^{(\ell)}$ be the class-$k$ mean representation at layer $\ell$ (where $\mathcal{I}_k$ is the index set of class $k$) and $\bar{h}_G^{(\ell)} = \frac{1}{n}\sum_{i=1}^n h_i^{(\ell)}$ the global mean. Define the within-class and between-class covariance matrices:
\begin{equation}
  \Sigma_W^{(\ell)} = \frac{1}{n} \sum_{k=1}^C \sum_{i \in \mathcal{I}_k} \bigl(h_i^{(\ell)} - \bar{h}_k^{(\ell)}\bigr)\bigl(h_i^{(\ell)} - \bar{h}_k^{(\ell)}\bigr)^\top, \qquad
  \Sigma_B^{(\ell)} = \frac{1}{C} \sum_{k=1}^C \bigl(\bar{h}_k^{(\ell)} - \bar{h}_G^{(\ell)}\bigr)\bigl(\bar{h}_k^{(\ell)} - \bar{h}_G^{(\ell)}\bigr)^\top.
\end{equation}
By the law of total covariance, the centered feature covariance $\widetilde{\Sigma}^{(\ell)} = \frac{1}{n} \widetilde{H}^{(\ell)} (\widetilde{H}^{(\ell)})^\top$ (where $\widetilde{H}^{(\ell)} = H^{(\ell)} - \bar{h}_G^{(\ell)} \mathbf{1}_n^\top$) decomposes orthogonally as
\begin{equation}
  \widetilde{\Sigma}^{(\ell)} = \Sigma_B^{(\ell)} + \Sigma_W^{(\ell)},
  \label{eq:anova_decomp}
\end{equation}
and shares the same positive eigenvalues as the centered Gram matrix $\widetilde{G}^{(\ell)} = \frac{1}{n}(\widetilde{H}^{(\ell)})^\top \widetilde{H}^{(\ell)}$.

\begin{assumption}[Balanced Classification and Neural Collapse Regime]
\label{ass:nc}
Consider a balanced $C$-class classification problem ($C \ge 2$, $n_c = n/C$) with centered one-hot targets $Y$. As the training error vanishes ($E \to 0$), the penultimate-layer representation satisfies:
\begin{enumerate}
  \item \emph{(NC1: Within-class variability collapse)} $\tr(\Sigma_W^{(\ell)}) / \tr(\Sigma_B^{(\ell)}) \to 0$.
  \item \emph{(NC2: Simplex ETF convergence)} The centered class means $\tilde{\mu}_k = \bar{h}_k^{(\ell)} - \bar{h}_G^{(\ell)}$ converge (up to vanishing error) to a simplex equiangular tight frame: $\|\tilde{\mu}_k\|_2 = \rho > 0$ for all $k$ and $\ip{\tilde{\mu}_k}{\tilde{\mu}_{k'}} = -\frac{\rho^2}{C-1}$ for all $k \neq k'$.
\end{enumerate}
\end{assumption}

\begin{remark}[Empirical and Theoretical Justification of Assumption~\ref{ass:nc}]
Assumption~\ref{ass:nc} is not an artificial restriction: \citet{papyan2020prevalence} documented that NC1 and NC2 emerge universally across seven benchmark datasets (MNIST, FashionMNIST, CIFAR-10/100, SVHN, STL-10, ImageNet) and standard architectures (VGG, ResNet, DenseNet) during the terminal phase of training. Theoretically, \citet{mixon2022neural} proved that simplex ETF configurations satisfying NC1--NC2 are global minimizers of unconstrained feature models under both squared-error and cross-entropy losses. When class sizes are strongly imbalanced, minority classes collapse toward one another (\emph{minority collapse}, \citealt{fang2021exploring})---a phenomenon closely analogous to the imbalanced-class bias in high-dimensional SVM analyzed by \citet{nakayama2017support, nakayama2021robust, nakayama2022optimal}. For squared-error loss specifically, \citet{han2022neural} further derived closed-form central-path dynamics predicting NC1--NC2.
\end{remark}

\begin{theorem}[\novel{Effective Rank Bounds and Terminal Spectral Collapse}]
\label{thm:terminal_rank}
Let $G \in \R^{n \times n}$ be any nonzero symmetric positive semidefinite matrix of rank $r = \rank(G) \ge 1$. Then:
\begin{enumerate}
  \item \emph{(Universal bounds.)} Both the participation ratio and the entropy-based effective rank \eqref{eq:pr_def} satisfy
  \begin{equation}
    1 \le \PR(G) \le r, \qquad 1 \le \erank(G) \le r,
    \label{eq:rank_sandwich}
  \end{equation}
  with equality on the right if and only if all $r$ positive eigenvalues of $G$ are equal.

  \item \emph{(Spectral collapse under neural collapse.)} Under Assumption~\ref{ass:nc}, as $E \to 0$, the normalized eigenvalues $p_j^{(\ell)} = \lambda_j(\widetilde{G}^{(\ell)}) / \tr(\widetilde{G}^{(\ell)})$ converge to
  \begin{equation}
    p_j^{(\ell)} \longrightarrow \begin{cases}
      \frac{1}{C-1}, & j = 1, \dots, C-1, \\
      0, & j = C, \dots, n,
    \end{cases}
  \end{equation}
  and consequently both dimensionality measures converge to the simplex dimension:
  \begin{equation}
    \PR\bigl(\widetilde{G}^{(\ell)}\bigr) \longrightarrow C - 1, \qquad
    \erank\bigl(\widetilde{G}^{(\ell)}\bigr) \longrightarrow C - 1.
    \label{eq:collapse_limit}
  \end{equation}
\end{enumerate}
\end{theorem}

\begin{proof}
\emph{Part 1.} Let $\lambda_1 \ge \dots \ge \lambda_r > 0$ be the positive eigenvalues of $G$, and set $p_j = \lambda_j / \sum_{i=1}^r \lambda_i > 0$ so that $\sum_{j=1}^r p_j = 1$.

For $\PR(G) = \bigl(\sum_{j=1}^r p_j^2\bigr)^{-1}$: since $p_j \in (0, 1]$, we have $p_j^2 \le p_j$, so $\sum_{j=1}^r p_j^2 \le \sum_{j=1}^r p_j = 1$, giving $\PR(G) \ge 1$. For the upper bound, apply the Cauchy--Schwarz inequality to the vectors $(1, \dots, 1)$ and $(p_1, \dots, p_r)$:
\begin{equation*}
  1 = \left(\sum_{j=1}^r 1 \cdot p_j\right)^2 \le \left(\sum_{j=1}^r 1^2\right) \left(\sum_{j=1}^r p_j^2\right) = r \sum_{j=1}^r p_j^2.
\end{equation*}
Rearranging yields $\PR(G) \le r$, with equality if and only if $p_1 = \dots = p_r = 1/r$.

For $\erank(G) = \exp\bigl(-\sum_{j=1}^r p_j \log p_j\bigr)$: since $p_j \in (0, 1]$, $-\log p_j \ge 0$, so the Shannon entropy $H(p) = -\sum_{j=1}^r p_j \log p_j \ge 0$ and $\erank(G) \ge e^0 = 1$. For the upper bound, apply Jensen's inequality to the strictly concave function $t \mapsto \log t$:
\begin{equation*}
  H(p) - \log r = \sum_{j=1}^r p_j \log\!\left(\frac{1}{r p_j}\right) \le \log\!\left(\sum_{j=1}^r p_j \cdot \frac{1}{r p_j}\right) = \log 1 = 0.
\end{equation*}
Hence $H(p) \le \log r$, so $\erank(G) \le r$, with equality if and only if $p_1 = \dots = p_r = 1/r$.

\emph{Part 2.} Let $M = [\tilde{\mu}_1, \dots, \tilde{\mu}_C] \in \R^{m_\ell \times C}$. Under NC2, the Gram matrix of class means is
\begin{equation*}
  M^\top M = \rho^2 \frac{C}{C-1}\left(I_C - \frac{1}{C}\mathbf{1}_C \mathbf{1}_C^\top\right).
\end{equation*}
Since $I_C - \frac{1}{C}\mathbf{1}_C \mathbf{1}_C^\top$ is an orthogonal projection matrix of rank $C - 1$, its eigenvalues are $1$ with multiplicity $C-1$ and $0$ with multiplicity $1$. Therefore, $\Sigma_B^{(\ell)} = \frac{1}{C} M M^\top$ shares the exact same nonzero eigenvalues as $\frac{1}{C} M^\top M$, namely
\begin{equation*}
  \lambda_1\bigl(\Sigma_B^{(\ell)}\bigr) = \dots = \lambda_{C-1}\bigl(\Sigma_B^{(\ell)}\bigr) = \frac{\rho^2}{C-1}, \qquad
  \lambda_j\bigl(\Sigma_B^{(\ell)}\bigr) = 0 \quad (j \ge C).
\end{equation*}
In particular, $\tr(\Sigma_B^{(\ell)}) = \rho^2$. Now normalize the decomposition \eqref{eq:anova_decomp} by $\tr(\Sigma_B^{(\ell)}) = \rho^2$:
\begin{equation*}
  \frac{\widetilde{\Sigma}^{(\ell)}}{\rho^2} = \frac{\Sigma_B^{(\ell)}}{\rho^2} + \frac{\Sigma_W^{(\ell)}}{\rho^2}.
\end{equation*}
By NC1, $\opnorm{\Sigma_W^{(\ell)} / \rho^2} \le \tr(\Sigma_W^{(\ell)}) / \rho^2 = \tr(\Sigma_W^{(\ell)}) / \tr(\Sigma_B^{(\ell)}) \to 0$. Applying Weyl's inequality \citep{horn2012matrix}, every eigenvalue of $\widetilde{\Sigma}^{(\ell)} / \rho^2$ converges to the corresponding eigenvalue of $\Sigma_B^{(\ell)} / \rho^2$, i.e., $\frac{1}{C-1}$ for $j \le C-1$ and $0$ for $j \ge C$. Since $\tr(\widetilde{\Sigma}^{(\ell)}) / \rho^2 = 1 + \tr(\Sigma_W^{(\ell)})/\rho^2 \to 1$, the normalized weights $p_j^{(\ell)}$ converge to the same limit. Continuity of $\PR$ and $\erank$ on the probability simplex yields \eqref{eq:collapse_limit}.
\end{proof}

\begin{proposition}[\novel{Residual Lower Bound on Penultimate Spectral Energy}]
\label{prop:res_gap}
For any network with output $f(X) = W^{(L)} H^{(L-1)}$ and residual $E = f(X) - Y$, suppose the readout matrix satisfies $\opnorm{W^{(L)}} > 0$. Then for every $j \in \{1, \dots, C\}$,
\begin{equation}
  \sqrt{\lambda_j\bigl(G^{(L-1)}\bigr)} \ge \frac{\sigma_j(Y) - \opnorm{E}}{\sqrt{n}\,\opnorm{W^{(L)}}},
  \label{eq:res_gap_lb}
\end{equation}
where $\sigma_j(Y)$ is the $j$-th singular value of $Y$. In particular, for balanced centered one-hot targets ($\sigma_1(Y) = \dots = \sigma_{C-1}(Y) = \sqrt{n/C}$), whenever $\opnorm{E} < \sqrt{n/C}$ we have
\begin{equation}
  \lambda_{C-1}\bigl(G^{(L-1)}\bigr) \ge \frac{\bigl(C^{-1/2} - n^{-1/2}\opnorm{E}\bigr)^2}{\opnorm{W^{(L)}}^2} > 0.
\end{equation}
\end{proposition}

\begin{proof}
Write $f(X) = Y + E$. By Weyl's inequality for singular values (applied to the symmetric dilation $\bigl[\begin{smallmatrix}0 & A\\ A^\top & 0\end{smallmatrix}\bigr]$), $|\sigma_j(f(X)) - \sigma_j(Y)| \le \opnorm{E}$, so $\sigma_j(f(X)) \ge \sigma_j(Y) - \opnorm{E}$. On the other hand, by the min-max (Courant--Fischer) characterization of singular values, for any matrices $A, B$,
\begin{equation*}
  \sigma_j(AB) \le \opnorm{A}\,\sigma_j(B).
\end{equation*}
Applying this to $f(X) = W^{(L)} H^{(L-1)}$ and noting that $\sigma_j(H^{(L-1)}) = \sqrt{n \lambda_j(G^{(L-1)})}$ gives
\begin{equation*}
  \sigma_j(Y) - \opnorm{E} \le \sigma_j(f(X)) \le \opnorm{W^{(L)}} \sqrt{n \lambda_j\bigl(G^{(L-1)}\bigr)}.
\end{equation*}
Dividing by $\sqrt{n}\,\opnorm{W^{(L)}}$ proves \eqref{eq:res_gap_lb}. For balanced centered one-hot targets, $Y Y^\top = \frac{n}{C}(I_C - \frac{1}{C}\mathbf{1}_C \mathbf{1}_C^\top)$, whose top $C-1$ eigenvalues equal $n/C$; hence $\sigma_j(Y) = \sqrt{n/C}$ for $j = 1, \dots, C-1$. Substituting into \eqref{eq:res_gap_lb} and squaring yields the final inequality.
\end{proof}

\subsection{Connection to High-Dimensional Strongly Spiked Eigenvalue Models (SSEM)}
\label{sec:ssem_connection}

\novel{A particularly illuminating perspective emerges when we view a wide intermediate layer ($m_\ell \gg n$) through the lens of high-dimensional multivariate analysis \citep{hall2005geometric, aoshima2018review}. In the framework of \citet{aoshima2018two}, high-dimensional covariance matrices are partitioned into two disjoint structural regimes based on the spikedness ratio $\lambda_1^2 / \tr(\Sigma^2)$: the \emph{non-strongly spiked eigenvalue (NSSE) model}, where $\lambda_1^2 / \tr(\Sigma^2) \to 0$ as dimension grows and pairwise sample distances concentrate deterministically \citep{hall2005geometric, nakayama2017support}, and the \emph{strongly spiked eigenvalue (SSE / SSEM) model}, where the leading eigenvalues account for a non-negligible (or dominant) fraction of $\tr(\Sigma^2)$ \citep{yata2013pca, ishii2014first, aoshima2018two}.}

\novel{In raw high-dimensional classification with support vector machines, a strong nuisance spike breaks the deterministic geometric representation and induces stochastic inconsistency even when the spike is orthogonal to the class-mean difference \citep{ishii2014first, nakayama2026spiked}, requiring explicit bias or spike correction \citep{nakayama2017support, nakayama2020bias}. Remarkably, error-driven neural network training operates in the \emph{opposite direction}: a wide hidden layer initialized with random weights begins in an NSSEM-like diffuse bulk geometry, and gradient flow actively synthesizes a \emph{task-aligned SSEM geometry} whose leading $C - 1$ spikes carry virtually all spectral energy.}

\begin{proposition}[\novel{Dynamic NSSEM-to-SSEM Transition under Error-Driven Training}]
\label{prop:nssem_ssem}
\novel{Under Assumption~\ref{ass:nc}, define the Aoshima--Yata spikedness ratio of the centered hidden-layer Gram matrix $\widetilde{G}^{(\ell)}$ on its top $C-1$ modes by
\begin{equation}
  \rho_{\mathrm{SSE}}^{(\ell)} = \frac{\sum_{j=1}^{C-1} \bigl(\lambda_j(\widetilde{G}^{(\ell)})\bigr)^2}{\tr\bigl((\widetilde{G}^{(\ell)})^2\bigr)} \in [0, 1].
  \label{eq:sse_ratio}
\end{equation}
As training error $E \to 0$, the hidden-layer representation undergoes a dynamic transition into a $(C-1)$-spiked SSEM regime:}
\begin{enumerate}
  \item \novel{$\rho_{\mathrm{SSE}}^{(\ell)} \longrightarrow 1$, and each individual leading spike satisfies $\lambda_j(\widetilde{G}^{(\ell)})^2 / \tr((\widetilde{G}^{(\ell)})^2) \longrightarrow \frac{1}{C-1} > 0$ for $j = 1, \dots, C-1$.}
  \item \novel{The normalized spectral gap separating the $C-1$ task spikes from the bulk satisfies}
  \begin{equation}
    \frac{\lambda_{C-1}(\widetilde{G}^{(\ell)}) - \lambda_C(\widetilde{G}^{(\ell)})}{\tr(\widetilde{G}^{(\ell)})} \longrightarrow \frac{1}{C - 1} > 0.
    \label{eq:ssem_gap}
  \end{equation}
\end{enumerate}
\end{proposition}

\begin{proof}
By Theorem~\ref{thm:terminal_rank}(2), the normalized eigenvalues $p_j^{(\ell)} = \lambda_j(\widetilde{G}^{(\ell)}) / \tr(\widetilde{G}^{(\ell)})$ satisfy $p_j^{(\ell)} \to \frac{1}{C-1}$ for $j = 1, \dots, C-1$ and $p_j^{(\ell)} \to 0$ for $j \ge C$. Dividing numerator and denominator of \eqref{eq:sse_ratio} by $\bigl(\tr(\widetilde{G}^{(\ell)})\bigr)^2$ yields
\begin{equation*}
  \rho_{\mathrm{SSE}}^{(\ell)} = \frac{\sum_{j=1}^{C-1} (p_j^{(\ell)})^2}{\sum_{j=1}^n (p_j^{(\ell)})^2}
  = \frac{\sum_{j=1}^{C-1} (p_j^{(\ell)})^2}{\sum_{j=1}^{C-1} (p_j^{(\ell)})^2 + \sum_{j=C}^n (p_j^{(\ell)})^2}.
\end{equation*}
Since $\sum_{j=C}^n (p_j^{(\ell)})^2 \le \bigl(\sum_{j=C}^n p_j^{(\ell)}\bigr)^2 = \bigl(1 - \sum_{j=1}^{C-1} p_j^{(\ell)}\bigr)^2 \to 0$ while $\sum_{j=1}^{C-1} (p_j^{(\ell)})^2 \to (C-1) \cdot \frac{1}{(C-1)^2} = \frac{1}{C-1}$, it follows immediately that $\rho_{\mathrm{SSE}}^{(\ell)} \to 1$ and $(p_j^{(\ell)})^2 / \sum_{i=1}^n (p_i^{(\ell)})^2 \to \frac{1}{C-1}$ for each $j \le C-1$. Finally,
\begin{equation*}
  \frac{\lambda_{C-1}(\widetilde{G}^{(\ell)}) - \lambda_C(\widetilde{G}^{(\ell)})}{\tr(\widetilde{G}^{(\ell)})}
  = p_{C-1}^{(\ell)} - p_C^{(\ell)} \longrightarrow \frac{1}{C-1} - 0 = \frac{1}{C-1},
\end{equation*}
which proves \eqref{eq:ssem_gap}.
\end{proof}

\begin{remark}[Dual Role of Strong Spikes: Nuisance vs.\ Learned Signal]
\novel{Proposition~\ref{prop:nssem_ssem} clarifies a striking duality between high-dimensional statistics and deep representation learning. In classical high-dimensional classification \citep{ishii2014first, aoshima2018two, nakayama2026spiked}, a strong spike in the raw input covariance is a \emph{confounding nuisance} that dominates inner products and degrades linear classifiers unless explicitly projected out. In a neural network trained in the feature-learning regime, by contrast, backpropagation creates strong spikes \emph{aligned with the target subspace} $\Sigma_B^{(\ell)}$. Moreover, by \eqref{eq:ssem_gap} and Theorem~\ref{thm:dk_nn}, this emergent SSEM gap $\delta_{\{1,\dots,C-1\}}^{(\ell)} / \tr(\widetilde{G}^{(\ell)}) \to (C-1)^{-1}$ actively \emph{stabilizes} the learned eigenspace against subsequent weight perturbations or noise.}
\end{remark}

%% file: sections/07_experiments.tex
\section{Numerical Experiments}
\label{sec:experiments}

We focus our empirical evaluation directly on the paper's main theoretical contributions across three core experiments: (1)~high-dimensional wide-layer asymptotics ($m \in [64, 4096]$, fixed $n$), (2)~non-asymptotic loss-drop perturbation bounds in a nonlinear MLP, and (3)~spectral collapse and NSSEM-to-SSEM transition on three benchmark real-world datasets. All experiments are implemented in Python (PyTorch and NumPy, double precision \texttt{float64}, fixed seed 42) in the unified script \texttt{run\_all\_experiments.py} for full reproducibility without external downloads.

\subsection{\novel{Experiment 1: High-Dimensional Wide-Layer Asymptotics ($m \to \infty$, Fixed $n$)}}
\begin{figure}[!htbp]
  \centering
  \includegraphics[width=\textwidth]{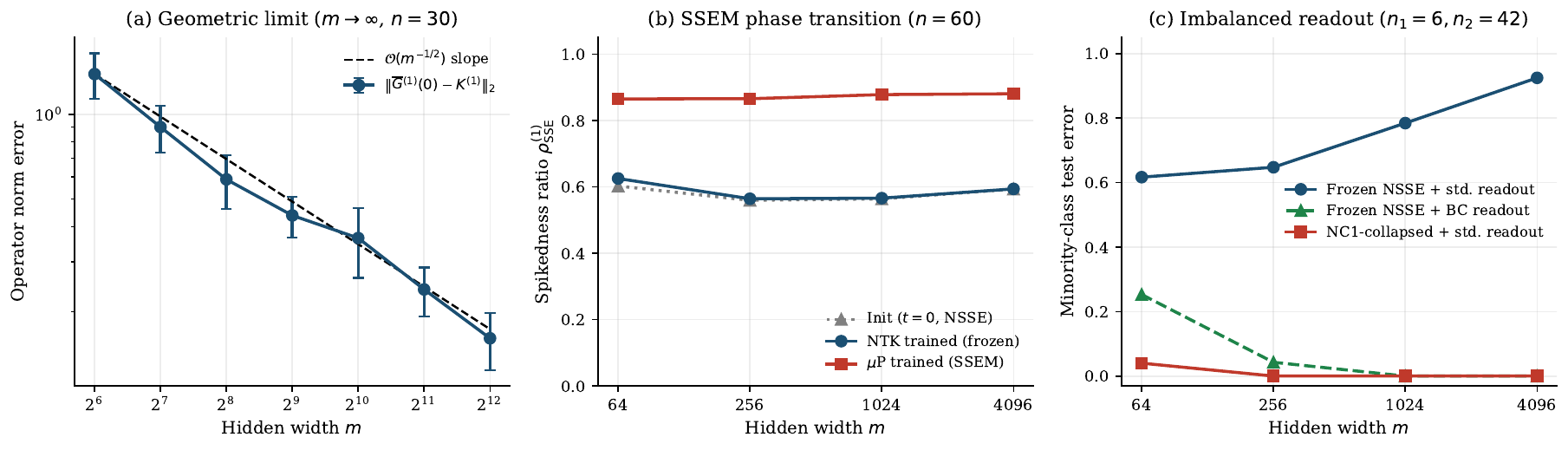}
  \caption{Verification of Section~\ref{sec:hdlss_asymptotics} (high-dimensional wide-layer asymptotics as $m \to \infty$ with $n$ fixed). (a) $\mathcal{O}(m^{-1/2})$ convergence of $\overline{G}^{(1)}(0)$ to the deterministic NNGP limit $K^{(1)}$ (Theorem~\ref{thm:hdlss_geom}). (b) NTK freezing vs.\ $\mu$P-induced SSEM phase transition in $\rho_{\mathrm{SSE}}^{(1)}$ (Theorem~\ref{thm:hdlss_dichotomy}). (c) Strong inconsistency (minority error $\to 1$) under frozen imbalanced NSSE layers vs.\ complete elimination via BC readout or NC1 collapse (Theorem~\ref{thm:readout_bias}).}
  \label{fig:hdlss_asymptotics}
\end{figure}

To directly test the three centerpiece theorems of Section~\ref{sec:hdlss_asymptotics} (Theorems~\ref{thm:hdlss_geom}, \ref{thm:hdlss_dichotomy}, and~\ref{thm:readout_bias}), we conduct a three-part wide-layer experiment with hidden width growing up to $m = 4096$ while $n$ remains fixed.
\begin{enumerate}
  \item \emph{Deterministic geometric representation (Theorem~\ref{thm:hdlss_geom}).} With $n = 30$, $d = 10$, ReLU activation, and $m \in \{64, 128, 256, 512, 1024, 2048, 4096\}$, we compare $\overline{G}^{(1)}(0)$ against the high-precision ReLU NNGP kernel $K^{(1)}$. As shown in Figure~\ref{fig:hdlss_asymptotics}(a), the mean operator-norm error $\opnorm{\overline{G}^{(1)}(0) - K^{(1)}}$ decays cleanly from $1.387$ ($m=64$) to $0.161$ ($m=4096$), tracking the exact $\mathcal{O}(m^{-1/2})$ reference slope.
  \item \emph{NTK freezing vs.\ $\mu$P SSEM phase transition (Theorem~\ref{thm:hdlss_dichotomy}).} On a fixed binary classification dataset ($n = 60, d = 12$) across $m \in \{64, 256, 1024, 4096\}$, we track the strongly spiked spectral ratio $\rho_{\mathrm{SSE}}^{(1)} = \lambda_1(\widetilde{G}^{(1)})^2 / \tr((\widetilde{G}^{(1)})^2)$. Table~\ref{tab:hdlss_asymptotics} and Figure~\ref{fig:hdlss_asymptotics}(b) show that under NTK scaling $\rho_{\mathrm{SSE}}^{(1)}$ remains frozen at its initialization level ($0.56$--$0.63$), whereas under $\mu$P scaling it jumps sharply to $0.865$--$0.880$ across all widths, confirming an error-driven SSEM phase transition.
  \item \emph{Imbalanced-class readout bias and elimination (Theorem~\ref{thm:readout_bias}).} \rev{As a controlled penultimate-layer verification of Theorem~\ref{thm:readout_bias}'s exact threshold $\kappa > \bar{\Delta}$, we directly simulate penultimate representations satisfying Assumption~\ref{ass:hdlss_readout} ($n_1 = 6$, $n_2 = 42$, 15 independent trials per width; end-to-end imbalanced deep training is left for future empirical study)} with $\bar{\Delta} = 0.25$, $\bar{\tau}_1 = 2.0$, and $\bar{\tau}_2 = 0.5$, so $\kappa = \bar{\tau}_1/n_1 - \bar{\tau}_2/n_2 = 0.3214 > \bar{\Delta}$. Under a frozen NSSE layer with the standard linear readout (which coincides asymptotically for minimum-norm MSE and max-margin training), the minority-class (class~1) test error diverges toward $1$ as $m$ grows ($0.617 \to 0.925$ at $m=4096$), verifying strong inconsistency \eqref{eq:strong_inconsist}. Applying the bias-corrected (BC) intercept \citep{nakayama2017support} drives the minority error to $0.000$ by $m = 1024$; likewise, $5\times$ within-class variance contraction mimicking $\mu$P NC1 collapse ($\kappa = 0.064 < \bar{\Delta}$) drives the standard readout error to $0.000$ by $m = 256$ (Table~\ref{tab:hdlss_asymptotics}, Figure~\ref{fig:hdlss_asymptotics}(c)).
\end{enumerate}

\begin{table}[!htbp]
  \centering
  \caption{High-dimensional wide-layer asymptotics ($m \to \infty$, fixed $n$) verifying Theorems~\ref{thm:hdlss_geom}, \ref{thm:hdlss_dichotomy}, and~\ref{thm:readout_bias} (Experiment~1).}
  \label{tab:hdlss_asymptotics}
  \resizebox{\textwidth}{!}{%
  \begin{tabular}{@{}rccccccc@{}}
    \toprule
    & Geom.\ error & \multicolumn{3}{c}{SSEM ratio $\rho_{\mathrm{SSE}}^{(1)}$} & \multicolumn{3}{c}{Minority-class readout error ($\kappa = 0.3214 > \bar{\Delta} = 0.25$)} \\
    \cmidrule(lr){2-2} \cmidrule(lr){3-5} \cmidrule(lr){6-8}
    Width $m$ & $\opnorm{\overline{G}^{(1)}(0) - K^{(1)}}$ & Init & NTK (frozen) & $\mu$P (SSEM) & Frozen + Std & Frozen + BC & NC1 + Std \\
    \midrule
    $64$   & $1.387$ & $0.602$ & $0.625$ & $0.865$ & $0.617$ & $0.253$ & $0.040$ \\
    $256$  & $0.588$ & $0.559$ & $0.564$ & $0.865$ & $0.648$ & $0.043$ & $0.000$ \\
    $1024$ & $0.364$ & $0.563$ & $0.566$ & $0.878$ & $0.784$ & $0.000$ & $0.000$ \\
    $4096$ & $0.161$ & $0.593$ & $0.593$ & $0.880$ & $0.925$ & $0.000$ & $0.000$ \\
    \bottomrule
  \end{tabular}%
  }
\end{table}

\subsection{\novel{Experiment 2: Non-Asymptotic Perturbation Bounds in a Nonlinear MLP}}
We next evaluate the non-asymptotic loss-drop bounds of Theorems~\ref{thm:weight_drift}--\ref{thm:dk_nn} on a two-layer $\tanh$ MLP ($L_\phi = 1$, $d = 20$, $m = 64$, $c = 3$) trained on $n = 120$ synthetic samples drawn from a three-component Gaussian mixture. Starting from initial loss $\cL(0) = 0.7735$ and initial eigengap $\delta_{\{1,2\}}^{(1)}(0) = \lambda_2^{(1)}(0) - \lambda_3^{(1)}(0) = 3.6953$, we run gradient descent with $\eta = 0.005$ for $1{,}800$ steps, driving the loss down to $\cL(T) = 0.0575$ with zero bound violations across all recorded checkpoints.

\begin{figure}[!htbp]
  \centering
  \includegraphics[width=\textwidth]{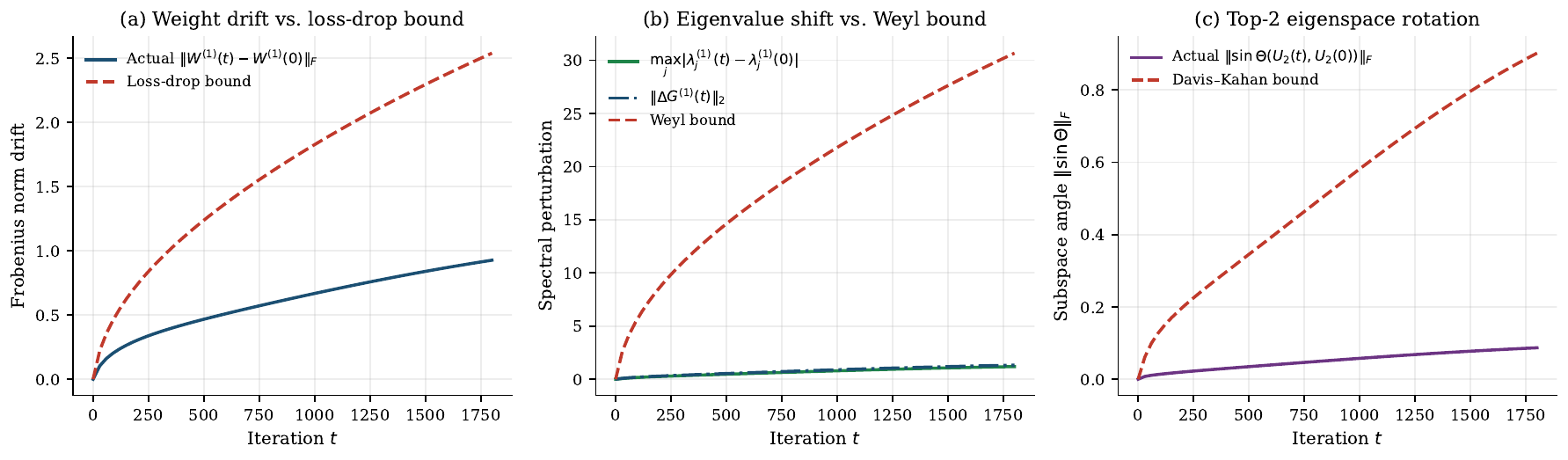}
  \caption{Nonlinear two-layer $\tanh$ MLP ($d=20, m=64, n=120$, $\eta=0.005$, $1{,}800$ steps): comparison of actual trajectories against Theorems~\ref{thm:weight_drift}--\ref{thm:dk_nn} as training loss decreases from $0.7735$ to $0.0575$. (a) Weight drift. (b) Eigenvalue shift and Gram drift vs.\ Weyl bound. (c) Top-2 eigenspace rotation vs.\ Davis--Kahan bound.}
  \label{fig:drift_bounds}
\end{figure}

Figure~\ref{fig:drift_bounds} compares the actual trajectories against the theoretical upper bounds:
\begin{itemize}
  \item Final weight drift: $\fnorm{W^{(1)}(T) - W^{(1)}(0)} = 0.9264 \le 2.5384$ (Theorem~\ref{thm:weight_drift}).
  \item Final eigenvalue shift: $\max_j |\lambda_j^{(1)}(T) - \lambda_j^{(1)}(0)| = 1.1852 \le \opnorm{\Delta G^{(1)}} = 1.3165 \le 30.6678$ (Theorem~\ref{thm:weyl_nn}).
  \item Final top-2 eigenspace rotation: $\fnorm{\sin\Theta(U_2(T), U_2(0))} = 0.0869 \le 0.9017$ (Theorem~\ref{thm:dk_nn}).
\end{itemize}
All bounds hold strictly at every step and capture the $\sqrt{\cL(0) - \cL(t)}$ growth profile cleanly, \rev{with the expected slack on the Weyl bound ($30.67$ vs.\ $1.32$) arising from two explicit relaxations: replacing $\opnorm{\Delta H^{(1)}}$ by $\fnorm{\Delta H^{(1)}}$ and applying Cauchy--Schwarz over the full horizon $T$ in $\sqrt{\eta T \Delta\cL}$.}

\subsection{\novel{Experiment 3: Benchmark Real-World Datasets}}
Finally, we examine error-driven spectral evolution, terminal collapse (Theorem~\ref{thm:terminal_rank}), and the dynamic NSSEM-to-SSEM transition (Proposition~\ref{prop:nssem_ssem}) on three classic real-world datasets from the UCI/scikit-learn benchmark collection:
\begin{enumerate}
  \item \emph{UCI Optical Recognition of Handwritten Digits} ($n = 1{,}797$ total, $n_{\mathrm{train}} = 1{,}347$, $n_{\mathrm{test}} = 450$, $d = 64$, $C = 10$), trained with a 3-layer ReLU MLP ($64 \to 128 \to 64 \to 10$).
  \item \emph{Wisconsin Diagnostic Breast Cancer} ($n_{\mathrm{train}} = 426$, $n_{\mathrm{test}} = 143$, $d = 30$, $C = 2$), MLP architecture $30 \to 64 \to 32 \to 2$.
  \item \emph{UCI Wine} ($n_{\mathrm{train}} = 133$, $n_{\mathrm{test}} = 45$, $d = 13$, $C = 3$), MLP architecture $13 \to 64 \to 32 \to 3$.
\end{enumerate}
All inputs are standardized featurewise, and targets are centered one-hot vectors. To reach the terminal phase of training uniformly without per-dataset tuning, all three networks are trained with full-batch Adam (learning rate $4 \times 10^{-3}$, $2{,}000$ epochs) minimizing the $\ell_2$-regularized MSE objective $\cL(W) + \frac{\lambda}{2}\sum_k \fnorm{W^{(k)}}^2$ ($\lambda = 1.5 \times 10^{-3}$). \rev{Note that Theorem~\ref{thm:terminal_rank} and Proposition~\ref{prop:nssem_ssem} are geometric consequences of NC1--NC2 and hold regardless of the optimizer (GD, SGD, or Adam) or $\ell_2$ regularization used to reach the terminal phase \citep{papyan2020prevalence, mixon2022neural}.} Consistent with Theorem~\ref{thm:terminal_rank}, all spectral metrics are evaluated on the \emph{centered} penultimate Gram matrix $\widetilde{G}^{(2)} = \frac{1}{n}(H^{(2)} P_n)^\top (H^{(2)} P_n)$.

\begin{table}[!htbp]
  \centering
  \caption{Summary of initial versus final training metrics, centered penultimate spectral dimensionality ($\widetilde{G}^{(2)}$, $\ell = 2$), and neural collapse indicators on three benchmark datasets.}
  \label{tab:real_datasets}
  \resizebox{\textwidth}{!}{%
  \begin{tabular}{@{}lcccccccc@{}}
    \toprule
    Dataset ($C$) & MSE loss (init $\to$ final) & Train / Test Acc. & PR (init $\to$ final) & $\erank(\widetilde{G}^{(2)})$ (init $\to$ final) & NC1 ratio (init $\to$ final) & NC2 ETF (final) & $\opnorm{\Delta \widetilde{G}^{(2)}}$ \\
    \midrule
    UCI Digits ($10$)    & $9.736 \to 0.0028$ & $100.0\% / 98.7\%$ & $15.62 \to 8.26$ & $25.25 \to 9.06$ & $3.114 \to 0.016$ & $0.053$ & $4.89$ \\
    Breast Cancer ($2$)  & $1.922 \to 0.0012$ & $100.0\% / 97.2\%$ & $5.76 \to 1.23$  & $9.68 \to 1.46$  & $6.691 \to 0.136$ & $0.000$ & $4.18$ \\
    UCI Wine ($3$)       & $2.411 \to 0.0004$ & $100.0\% / 100.0\%$ & $6.35 \to 2.01$ & $10.75 \to 2.19$ & $2.874 \to 0.020$ & $0.050$ & $3.73$ \\
    \bottomrule
  \end{tabular}%
  }
\end{table}

\begin{figure}[!htbp]
  \centering
  \includegraphics[width=\textwidth]{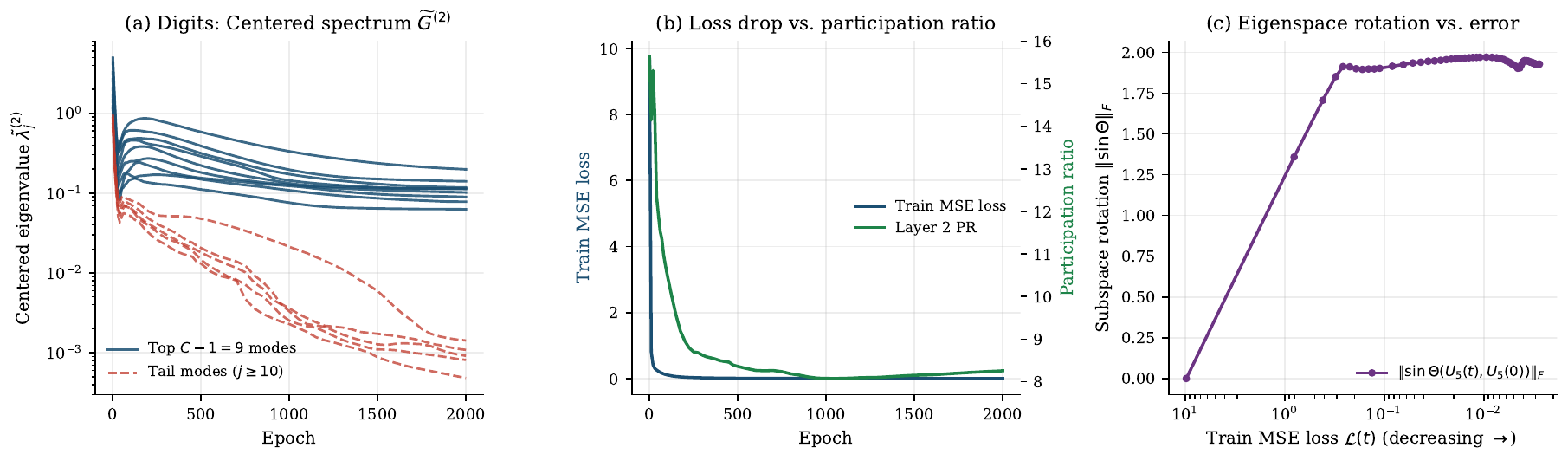}
  \caption{UCI Handwritten Digits ($C=10$, 3-layer ReLU MLP): (a) log-scale evolution of the leading $C-1=9$ and tail eigenvalues of the centered penultimate Gram matrix $\widetilde{G}^{(2)}$; (b) training MSE loss decrease paired with participation ratio; (c) top-5 eigenspace rotation $\fnorm{\sin\Theta(U_5(t), U_5(0))}$ as a function of decreasing training loss.}
  \label{fig:digits}
\end{figure}

\begin{figure}[!htbp]
  \centering
  \includegraphics[width=\textwidth]{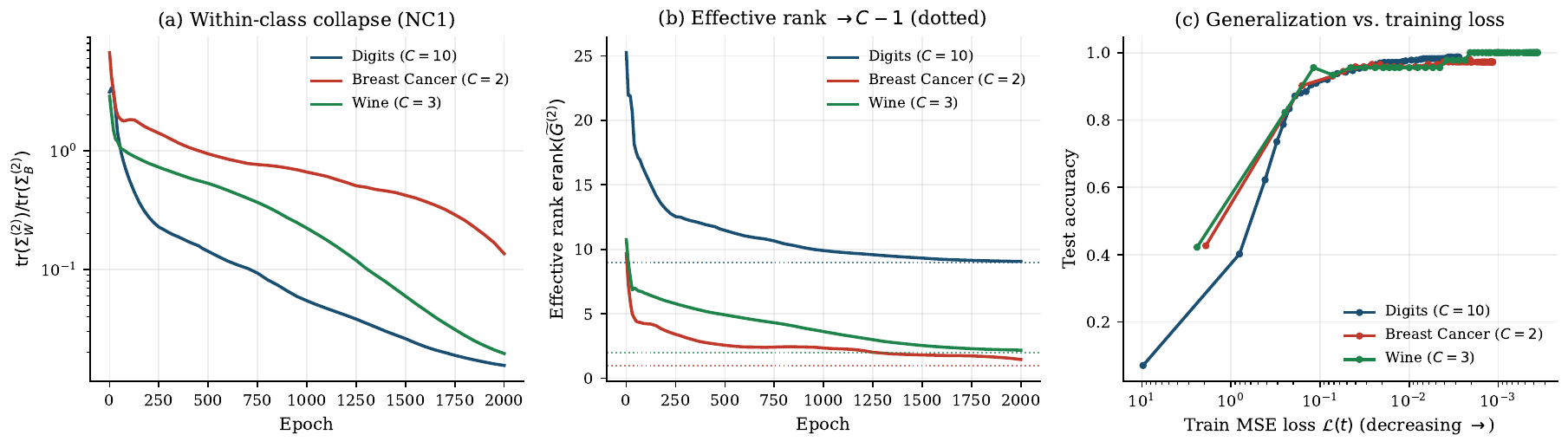}
  \caption{Cross-dataset verification of Theorem~\ref{thm:terminal_rank} on UCI Digits ($C=10$), Wisconsin Breast Cancer ($C=2$), and UCI Wine ($C=3$): (a) within-class collapse ratio (NC1); (b) centered effective rank $\erank(\widetilde{G}^{(2)})$ converging to the dotted $C-1$ limits; (c) test accuracy as training MSE loss decreases.}
  \label{fig:real_collapse}
\end{figure}

Table~\ref{tab:real_datasets} and Figures~\ref{fig:digits}--\ref{fig:real_collapse} reveal a striking consistency across all three datasets:
\begin{itemize}
  \item \emph{Spectral concentration onto $C-1$ modes.} On UCI Digits ($C = 10$), as training MSE drops from $9.736$ to $0.0028$ (test accuracy $98.7\%$), the leading $C-1 = 9$ eigenvalues of $\widetilde{G}^{(2)}$ form a tight, well-separated band ($0.063$--$0.198$), while the tail eigenvalues ($j \ge 10$) collapse by more than an order of magnitude ($0.0014, 0.0011, 0.0009$---a $44\times$ spectral cliff between $\tilde{\lambda}_9^{(2)}$ and $\tilde{\lambda}_{10}^{(2)}$). Simultaneously, the entropy-based effective rank drops cleanly from $25.25$ to $9.06$, matching $C - 1 = 9$ to within $0.7\%$.
  \item \emph{Error-driven eigenspace rotation.} Figure~\ref{fig:digits}(c) shows the subspace angle $\fnorm{\sin\Theta(U_5(t), U_5(0))}$ increasing smoothly as $\cL(t)$ drops, reaching $1.928$ on Digits (out of the maximum possible $\sqrt{5} \approx 2.236$), $0.804$ on Breast Cancer, and $1.051$ on Wine.
  \item \emph{Within-class variability collapse (NC1) and cross-dataset convergence.} Across all three benchmarks, $\tr(\Sigma_W^{(2)})/\tr(\Sigma_B^{(2)})$ collapses monotonically---by $200\times$ on UCI Digits ($3.114 \to 0.016$), $147\times$ on UCI Wine ($2.874 \to 0.020$), and $49\times$ on Breast Cancer ($6.691 \to 0.136$)---driving $\erank(\widetilde{G}^{(2)})$ directly onto the dotted $C-1$ limits ($9.06 \approx 9$, $2.19 \approx 2$, and $1.46 \approx 1$) and $\mathrm{PR}(\widetilde{G}^{(2)})$ to $8.26, 2.01, 1.23$, in complete agreement with Theorem~\ref{thm:terminal_rank} and Proposition~\ref{prop:nssem_ssem}. \rev{\emph{Multi-seed robustness:} Repeating the identical protocol across 5 independent random seeds ($42$--$46$, spanning both train/test splits and initializations) confirms tight reproducibility: UCI Digits achieves $98.8\% \pm 0.3\%$ test accuracy, $\erank(\widetilde{G}^{(2)}) = 9.07 \pm 0.02$, $\mathrm{PR} = 8.44 \pm 0.12$, and $\mathrm{NC1} = 0.013 \pm 0.001$; Breast Cancer achieves $96.6\% \pm 0.8\%$ test accuracy, $\erank = 1.94 \pm 0.35$, and $\mathrm{PR} = 1.39 \pm 0.13$; UCI Wine achieves $98.2\% \pm 1.7\%$ test accuracy, $\erank = 2.61 \pm 0.71$, and $\mathrm{PR} = 2.18 \pm 0.30$.}
\end{itemize}

%% file: sections/08_conclusion.tex
\section{Concluding Remarks}
\label{sec:conclusion}

In this paper, we developed a unified spectral and asymptotic theory explaining how hidden-layer eigen-representations in a neural network respond to changes in prediction error, placing the \novel{high-dimensional wide-layer limit ($m_\ell \to \infty$, fixed $n$)} at the center of the analysis:
\begin{enumerate}
  \item \novel{\emph{High-dimensional wide-layer asymptotics (Section~\ref{sec:hdlss_asymptotics}).} Viewing $H^{(\ell)} \in \R^{m_\ell \times n}$ as a high-dimensional feature representation as $m_\ell \to \infty$ with $n$ fixed, we proved that $\overline{G}^{(1)}(0)$ converges to the deterministic NNGP geometric representation $K^{(1)}$ at rate $\mathcal{O}_p(m^{-1/2})$ (Theorem~\ref{thm:hdlss_geom}), that NTK scaling freezes the layer in this NSSE geometric limit whereas $\mu$P feature learning \rev{injects a $\Theta_p(1)$ task-aligned spike perturbation $\Delta \overline{G}_{\mathrm{spike}}$ into $\overline{G}^{(1)}$} and triggers an SSEM phase transition (Theorem~\ref{thm:hdlss_dichotomy}), and that in the penultimate layer ($m_{L-1} \to \infty$) an imbalanced-class readout suffers strong inconsistency (minority error $\to 1$) whenever $\bar{\Delta} < \kappa = \bar{\tau}_1/n_1 - \bar{\tau}_2/n_2$, which is eliminated either by a bias-corrected (BC) readout intercept or by $\mu$P-induced within-class collapse (Theorem~\ref{thm:readout_bias}).}
  \item \emph{Exact finite-width dynamics and nonlinear perturbation bounds (Sections~\ref{sec:gram_dynamics}--\ref{sec:perturbation_bounds}).} Gradient flow induces an exact residual-driven ODE for $\dot{G}^{(\ell)}$ (Theorem~\ref{thm:gram_flow}), explicit error-to-eigenvalue sensitivities $\lambda_j^{(\ell)} = s_j^{2\ell/L}$ and $\lambda_j^{(1)} = y_j - |e_j|$ in balanced linear networks (Theorem~\ref{thm:balanced_ode}), and universal loss-drop Weyl and Davis--Kahan bounds governed by $\sqrt{\cL(t_1) - \cL(t_2)}$ for general Lipschitz networks (Theorems~\ref{thm:weight_drift}--\ref{thm:dk_nn}, Corollary~\ref{cor:lazy_vs_feature}).
  \item \emph{Terminal spectral collapse and SSEM transition (Section~\ref{sec:terminal_collapse}).} When classification error vanishes under neural collapse, the spectrum concentrates onto $C-1$ equal dominant modes, driving both the participation ratio and effective rank to $C-1$ (Theorem~\ref{thm:terminal_rank}), while Proposition~\ref{prop:nssem_ssem} formalizes the finite-width dynamic transition from an NSSEM-like random-feature bulk into a task-aligned $(C-1)$-spiked SSEM geometry \citep{aoshima2018two, nakayama2026spiked}.
\end{enumerate}

Several directions merit further study. First, extending the $m_\ell \to \infty$ high-dimensional readout analysis of Theorem~\ref{thm:readout_bias} to multi-class ($C \ge 3$) cross-entropy readouts is a natural next step. Second, extending our exact and perturbation-based dynamics to stochastic gradient descent (SGD) would quantify how mini-batch noise perturbs the NSSE-to-SSEM transition. Third, analyzing how self-attention layers and residual skip connections shape the layerwise high-dimensional geometric limit as embedding dimension grows remains an inviting avenue for future theoretical work.